\documentclass{article}

\usepackage{microtype}
\usepackage{graphicx}
\usepackage{subcaption}
\usepackage{booktabs} % for professional tables

\usepackage{hyperref}
\usepackage{xurl} % lets long URLs (e.g. NeurIPS proceedings hashes) break in the bibliography

\newcommand{\theHalgorithm}{\arabic{algorithm}}

\usepackage[preprint]{icml2027}

\usepackage{amsmath}
\usepackage{amssymb}
\usepackage{mathtools}
\usepackage{amsthm}

\usepackage{amsfonts}
\usepackage{nameref}
\usepackage{thmtools}
\usepackage{thm-restate}
\usepackage[utf8]{inputenc}
\usepackage[T1]{fontenc}
\usepackage{nicefrac}
\usepackage{xcolor}
\usepackage{tikz}
\usepackage{float}
\usetikzlibrary{decorations.pathreplacing,arrows.meta}

\usepackage[noend]{algpseudocode}
\makeatletter
\def\theHALG@line{\theHalgorithm.\arabic{ALG@line}} % unique hyperref anchors per algorithm line
\makeatother

\definecolor{frozenblue}{RGB}{24,91,170}

\usepackage[capitalize,noabbrev]{cleveref}

\usepackage[colorinlistoftodos,bordercolor=orange,backgroundcolor=orange!20,linecolor=orange,textsize=scriptsize]{todonotes}

\icmltitlerunning{Frozen FjORD: Faster Federated Learning via Staged Frozen Ordered Dropout}

\begin{document}

\twocolumn[
  \icmltitle{Frozen FjORD: Faster Federated Learning via Staged Frozen Ordered Dropout}

  % the [accepted] option to the icml2027 package.


  \icmlsetsymbol{equal}{*}

  \begin{icmlauthorlist}
    \icmlauthor{Daniil Kazantsev}{mbzuai}
    \icmlauthor{Nils Lukas}{mbzuai}
    \icmlauthor{Mohsen Guizani}{mbzuai}
    \icmlauthor{Samuel Horvath}{mbzuai} \\
    \icmlauthor{Eduard Gorbunov}{mbzuai}
    \icmlauthor{Maxim Panov}{mbzuai}
    \icmlauthor{Nikita Kotelevskii}{mbzuai}
  \end{icmlauthorlist}

  \icmlaffiliation{mbzuai}{Mohamed bin Zayed University of Artificial Intelligence (MBZUAI), Abu Dhabi, UAE}

  \icmlcorrespondingauthor{Daniil Kazantsev}{daniil.kazantsev@mbzuai.ac.ae}
  \icmlcorrespondingauthor{Nikita Kotelevskii}{nikita.kotelevskii@mbzuai.ac.ae}

  \icmlkeywords{Federated Learning, Ordered Dropout, FjORD, Heterogeneous Clients, Machine Learning, ICML}

  \vskip 0.3in
]



\printAffiliationsAndNotice{}  % no special notice (required even if empty)

\definecolor{odblue}{RGB}{47,91,211}
\definecolor{odred}{RGB}{229,57,53}
\definecolor{odgreen}{RGB}{46,125,50}
\definecolor{odgray}{RGB}{120,120,120}

% Theorem-style environments
\theoremstyle{plain}
\newtheorem{theorem}{Theorem}
\newtheorem{lemma}[theorem]{Lemma}
\newtheorem{proposition}[theorem]{Proposition}
\newtheorem{corollary}[theorem]{Corollary}
\newtheorem{claim}[theorem]{Claim}

% Definition-style environments with independent counters
\theoremstyle{definition}
\newtheorem{definition}{Definition}
\newtheorem{assumption}{Assumption}
% \declaretheorem[name=Assumption]{assumption}
\newtheorem{example}{Example}

\usetikzlibrary{calc}

% Colors matched to the Python/SVG version.
\definecolor{odred}{HTML}{E53935}
\definecolor{odgreen}{HTML}{2E7D32}
\definecolor{odgray}{HTML}{9E9E9E}
\definecolor{odblue}{HTML}{2F5BD3}
\definecolor{odlightred}{HTML}{FDEAEA}
\definecolor{odlightgreen}{HTML}{E8F5E9}
\definecolor{odlightgray}{HTML}{F2F2F2}
\definecolor{odlightblue}{HTML}{EEF4FF}
\definecolor{odbox}{HTML}{D0D5DD}
\definecolor{oddot}{HTML}{1F2A44}

\newcommand{\nk}[1]{\textcolor{red}{#1}}

\newcommand{\E}{\mathbb{E}}
\newcommand{\R}{\mathbb{R}}
\newcommand{\norm}[1]{\left\lVert #1\right\rVert}
\newcommand{\ip}[2]{\left\langle #1,#2\right\rangle}
\newcommand{\grad}{\nabla}
\newcommand{\1}{\mathbf{1}}

\newcommand{\OD}{\mathrm{OD}}
\newcommand{\rnd}{\mathrm{rnd}}
\newcommand{\fr}{\mathrm{fr}}

\newcommand{\PC}{\mathcal{P}}
\newcommand{\TC}{\mathcal{T}}
\newcommand{\AC}{\mathcal{A}}
\newcommand{\SC}{\mathcal{S}}

\begin{abstract}
Modern distributed systems include clients with varying computational resources, making it harder to train a shared global model when some clients lack sufficient resources. To address this problem, Ordered Dropout (OD) and its federated instantiation, FjORD, were proposed. The method restricts each client to the nested subnetworks of a shared model that fit its computational budget. However, its straightforward use can slow convergence because gradients from different subnetworks may conflict.
We study Frozen Ordered Dropout (Frozen OD), which samples widths throughout training and updates only the parameters added at the selected width. We call this set of parameters a ring. Its staged form, Staged Frozen OD, trains widths in order and keeps completed rings frozen. Their federated forms, Frozen FjORD and Staged Frozen FjORD, send only ring updates to the server. Each ring can use its own learning rate. We also propose and compare stationarity-complexity bounds for OD and Staged Frozen OD under different assumptions.
In experiments on synthetic, federated image and text tasks, we show improved optimization and predictive performance under a matched communication budget.

\end{abstract}

% !TEX root = ../main.tex

\section{Introduction}
\label{sec:introduction}
  Federated learning (FL; \citealp{kairouz2021advances, mcmahan2017communication, yang2019federated}) is a training paradigm for systems with distributed clients that does not require their data to be centralized.
  An important practical challenge is efficient training when clients differ in their computational capabilities. Such systems are dominant in practice and include clients with different resources, e.g., smartwatches, smartphones, or laptops, that train the same model~\citep{pfeiffer2023federated}.
  A recent technique, Ordered Dropout (OD; \citealp{horvath2021fjord}), and its federated instantiation, FjORD, address this challenge.
  Instead of dropping activations independently, as Dropout~\citep{srivastava2014dropout} does, OD selects ordered prefixes of the shared network, inducing a nested family of subnetworks. These subnetworks solve the same prediction task but use different numbers of shared parameters.
  As a result, each client can train and deploy a subnetwork of the size its computational budget allows, while still contributing to a shared global model.

  In OD, a trainable subnetwork of width \(k\) contains all smaller subnetworks of widths \(1,\ldots,k-1\) as prefixes, and their parameters are updated during training as well.
  Consequently, an update of a larger subnetwork also changes the parameters of those smaller subnetworks, potentially moving them away from good solutions when gradients across widths conflict.
  \begin{figure}[t!]
    \centering
    \resizebox{0.75\linewidth}{!}{%
        \begin{tikzpicture}[
    x=1cm,
    y=1cm,
    inputoutput/.style={
        circle,
        draw=odblue,
        fill=odlightblue,
        line width=1.6pt,
        minimum size=1.24cm,
        inner sep=0pt
    },
    redneuron/.style={
        circle,
        draw=odred,
        fill=odlightred,
        line width=1.8pt,
        minimum size=1.65cm,
        inner sep=0pt,
        font=\bfseries\fontsize{34}{36}\selectfont
    },
    greenneuron/.style={
        circle,
        draw=odgreen,
        fill=odlightgreen,
        line width=1.8pt,
        minimum size=1.65cm,
        inner sep=0pt,
        font=\bfseries\fontsize{28}{30}\selectfont
    },
    grayneuron/.style={
        circle,
        draw=odgray,
        fill=odlightgray,
        line width=1.8pt,
        minimum size=1.65cm,
        inner sep=0pt,
        font=\bfseries\fontsize{34}{36}\selectfont
    },
    rededge/.style={draw=odred, line width=2.3pt, line cap=round},
    rededgestrong/.style={draw=odred, line width=2.6pt, line cap=round},
    greenedge/.style={draw=odgreen, line width=2.7pt, line cap=round},
    greenedgestrong/.style={draw=odgreen, line width=3.0pt, line cap=round},
    grayedge/.style={draw=odgray, line width=2.0pt, line cap=round},
    layerbox/.style={draw=odbox, line width=0.9pt, rounded corners=8pt}
]

% ------------------------------------------------------------
% Coordinates
% ------------------------------------------------------------
\coordinate (I1) at (2.6,11.7);
\coordinate (I2) at (2.6,9.1);
\coordinate (I3) at (2.6,4.1);

\coordinate (L1)  at (8.7,12.3);
\coordinate (L2)  at (8.7,10.1);
\coordinate (Lk)  at (8.7,6.4);
\coordinate (Lkp) at (8.7,4.4);
\coordinate (Ln)  at (8.7,1.6);

\coordinate (R1)  at (15.3,12.3);
\coordinate (R2)  at (15.3,10.1);
\coordinate (Rk)  at (15.3,6.4);
\coordinate (Rkp) at (15.3,4.4);
\coordinate (Rn)  at (15.3,1.6);

\coordinate (O1) at (21.4,11.7);
\coordinate (O2) at (21.4,9.1);
\coordinate (O3) at (21.4,4.1);

% ------------------------------------------------------------
% Layer boxes
% ------------------------------------------------------------
\draw[layerbox] (7.3,0.35) rectangle (10.1,13.65);
\draw[layerbox] (13.9,0.35) rectangle (16.7,13.65);

% ------------------------------------------------------------
% Edges are drawn first, so nodes cover line endpoints.
% ------------------------------------------------------------

% Input -> first hidden layer.
\foreach \i in {I1,I2,I3} {
    \draw[rededge]         (\i) -- (L1);
    \draw[rededge]         (\i) -- (L2);
    \draw[rededgestrong]   (\i) -- (Lk);
    \draw[greenedgestrong] (\i) -- (Lkp);
    \draw[grayedge]        (\i) -- (Ln);
}

% Inactive gray edges between hidden layers, including k+1 <-> n.
\foreach \a in {L1,L2,Lk,Lkp,Ln} {
    \draw[grayedge] (\a) -- (Rn);
}
\foreach \b in {R1,R2,Rk,Rkp,Rn} {
    \draw[grayedge] (Ln) -- (\b);
}

% Frozen red block: first k neurons.
\foreach \a in {L1,L2,Lk} {
    \foreach \b in {R1,R2,Rk} {
        \draw[rededge] (\a) -- (\b);
    }
}

% Strong explicit red connection 1 -> k.
\draw[rededgestrong] (L1) -- (Rk);

% Active green edges through k+1, excluding connections to n.
\foreach \b in {R1,R2,Rk,Rkp} {
    \draw[greenedge] (Lkp) -- (\b);
}
\foreach \a in {L1,L2,Lk} {
    \draw[greenedge] (\a) -- (Rkp);
}

% Second hidden layer -> output.
\foreach \o in {O1,O2,O3} {
    \draw[rededge]         (R1)  -- (\o);
    \draw[rededge]         (R2)  -- (\o);
    \draw[rededgestrong]   (Rk)  -- (\o);
    \draw[greenedgestrong] (Rkp) -- (\o);
    \draw[grayedge]        (Rn)  -- (\o);
}

% ------------------------------------------------------------
% Nodes
% ------------------------------------------------------------
\foreach \i in {I1,I2,I3} {
    \node[inputoutput] at (\i) {};
}
\foreach \o in {O1,O2,O3} {
    \node[inputoutput] at (\o) {};
}

% Dots between input/output neurons, not below them.
\foreach \dy in {-0.34,0,0.34} {
    \fill[oddot] ($(2.6,6.6)+(0,\dy)$) circle (0.075cm);
    \fill[oddot] ($(21.4,6.6)+(0,\dy)$) circle (0.075cm);
}

% First hidden layer nodes.
\node[redneuron]   at (L1)  {$1$};
\node[redneuron]   at (L2)  {$2$};
\foreach \dy in {-0.34,0,0.34} {
    \fill[oddot] ($(8.7,8.2)+(0,\dy)$) circle (0.075cm);
}
\node[redneuron]   at (Lk)  {$k$};
\node[greenneuron] at (Lkp) {$k{+}1$};
\foreach \dy in {-0.34,0,0.34} {
    \fill[oddot] ($(8.7,2.9)+(0,\dy)$) circle (0.075cm);
}
\node[grayneuron]  at (Ln)  {$n$};

% Second hidden layer nodes.
\node[redneuron]   at (R1)  {$1$};
\node[redneuron]   at (R2)  {$2$};
\foreach \dy in {-0.34,0,0.34} {
    \fill[oddot] ($(15.3,8.2)+(0,\dy)$) circle (0.075cm);
}
\node[redneuron]   at (Rk)  {$k$};
\node[greenneuron] at (Rkp) {$k{+}1$};
\foreach \dy in {-0.34,0,0.34} {
    \fill[oddot] ($(15.3,2.9)+(0,\dy)$) circle (0.075cm);
}
\node[grayneuron]  at (Rn)  {$n$};

\end{tikzpicture}%
    }
    \caption{(Staged) Frozen OD, shown for the step from width \( k \) to \( k+1 \). The active subnetwork contains both the \textcolor{odred}{frozen weights} inherited from the smaller widths and the \textcolor{odgreen}{trainable weights} introduced at width \( k+1 \).
    Both are used in the forward pass, but gradients and optimizer updates are applied only to the \textcolor{odgreen}{newly introduced parameters}.
    The \textcolor{odgray}{gray} components are inactive.}
    \label{fig:frozen_od_diagram}
  \end{figure}
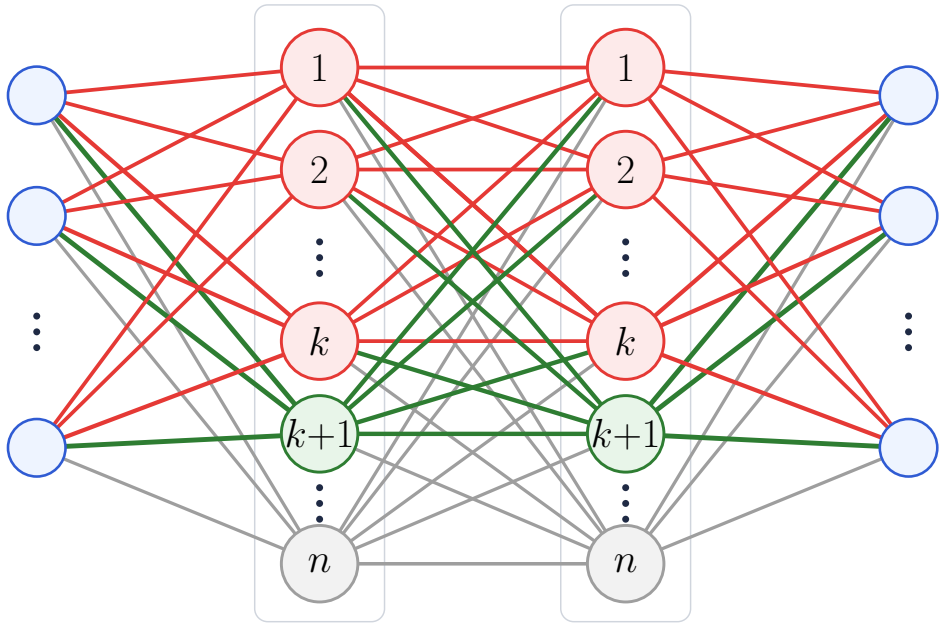
  Moreover, since OD updates the entire subnetwork, the learning rate it can use is constrained by the loss curvature of the shared prefix. Even when the newly added block has a flatter loss landscape that would allow larger step sizes, OD cannot benefit from it.

  To address these issues, we propose a partial-update mechanism. When a subnetwork of width \(k\) is selected, we keep its forward pass and training objective.
  However, we update only the parameters in the newly activated neurons, which were not used in the subnetwork of width \(k-1\). We call this set of parameters the ring corresponding to width \(k\). The parameters of smaller subnetworks stay frozen, so a larger-width update preserves them exactly.
  \emph{Frozen Ordered Dropout} (Frozen OD) samples a width at every step and applies this update, so a ring changes only when its own width is selected.
  Its practical acceleration, \emph{Staged Frozen Ordered Dropout} (Staged Frozen OD), trains the widths in increasing order, moving on when a stopping criterion is met and keeping completed rings frozen.
  Their FL counterparts are \emph{Frozen FjORD} and \emph{Staged Frozen FjORD}.

  The modification present in both versions provides two important optimization benefits. First, at a random parameter point and a fixed width, the loss Hessian of the incremental block is a submatrix of the Hessian of the whole subnetwork. Hence, its largest eigenvalue is no larger.
  This allows selecting block-specific learning rates and potentially larger steps for blocks with flat loss landscapes.
  Second, larger-width updates leave smaller-prefix parameters frozen, so they cannot move the smaller prefix away from its current solution due to poor initialization or an unfavorable optimization state in the larger network.
  We further derive stationarity-complexity bounds for OD and Staged Frozen OD under different assumptions.
  Empirically, we observe faster convergence and better performance under fixed budgets across synthetic, image, and text tasks.

  Freezing earlier ordered units has precedents: nested dropout's unit sweeping~\citep[Section~4.1]{pmlr-v32-rippel14} and, in FL, the progressive learning step of FedResCuE~\citep{zhu2022resilient}, which applies the gradient of a larger submodel's loss only to the parameters that this submodel adds.
  FedResCuE combines this step with an update of all parameters and a self-distillation loss in every local iteration, and its clients upload their whole submodel.
  We instead make only the ring update. Smaller subnetworks stay exactly frozen, clients upload only the ring, and we study the resulting schedules, block-specific learning rates, and complexity bounds.

  We summarize our \textbf{contributions} as follows.
  \begin{enumerate}
    \item We introduce Frozen OD, its practical staged modification, and their federated algorithms, Frozen FjORD and Staged Frozen FjORD. Their update rules keep smaller subnetworks exactly fixed during larger-width updates, allow block-specific learning rates, and communicate only the ring.

    \item We derive and compare sufficient stationarity-complexity bounds for OD and Staged Frozen OD under different assumptions.

    \item We evaluate our methods on synthetic SVD learning, heterogeneous federated CIFAR-10 and CIFAR-100, and federated LoRA fine-tuning, where our methods converge faster under a matched resources budget.
  \end{enumerate}

% !TEX root = ../main.tex

\section{Related work}
\label{sec:related_work}
  Federated learning (FL) is a learning paradigm in which a shared global model is trained by communicating with distributed clients~\citep{mcmahan2017communication}.  Its distinctive feature is that clients cannot transmit their data due to privacy concerns and can communicate only via messages sent to the server. Typically, those messages contain model updates computed after several local optimization steps~\citep{mcmahan2017communication}. The server receives those messages, aggregates them, and distributes the updated model to the clients. This represents a practical, yet very simplified setup.
  For example, it works reasonably well in the absence of data heterogeneity across clients and assumes a shared model architecture.
  
  However, modern practical FL systems face many challenges at various levels.
  These include optimization challenges~\citep{karimireddy2020scaffold, li2020federated, NEURIPS2020_564127c0}, communication efficiency~\citep{gupta2022quantizationrobustfederatedlearning}, privacy preservation~\citep{bonawitz2016practicalsecureaggregationfederated, geyer2017differentially, Wei20203454}, robustness~\citep{fang2020local}, personalization~\citep{NEURIPS2020_187acf79, kotelevskii2022fedpop, kotelevskii2023dirichletbaseduncertaintyquantificationpersonalized}, model ownership protection~\citep{bakr2026collaborativethresholdwatermarking}, etc.

  A challenge of particular relevance to this work is system heterogeneity, in which clients differ in their computing resources and cannot all train models of the same size.
  One possible remedy is to let each client train a smaller subnetwork of the shared global model, so that its cost matches the available budget while still contributing to a single global model.
  Federated Dropout~\citep{caldas2018expanding} selects random subnetworks of a shared model.
  HeteroFL~\citep{diao2021heterofl} instead assigns each client a fixed-width sub-block corresponding to its capacity.
  FedRolex~\citep{alam2022fedrolex} rolls the selected sub-model across the parameter space, so that all parts of the global model are trained evenly.
  Ordered Dropout (OD) and its federated instantiation FjORD~\citep{horvath2021fjord} organize the subnetworks as nested ordered prefixes of a shared model, where a subnetwork of width \( k \) contains all smaller subnetworks as prefixes. Hence, a model of any supported width can be extracted from a single trained model, which makes FjORD directly usable in FL.

  Our method builds directly on OD and FjORD, modifying their update rule while preserving their subnetwork structure.
  The OD mechanism itself is inspired by the classical Dropout layer~\citep{srivastava2014dropout}, initially proposed as a stochastic regularization method for neural networks.
  %
  % Beyond regularization, this mechanism was later reinterpreted in MC-Dropout as an approximate Bayesian inference procedure, where stochastic forward passes at test time provide a practical tool for uncertainty quantification~\citep{pmlr-v48-gal16}.
  %
  OD keeps the idea of deactivating units, but replaces the independent random mask with an ordered one, turning a regularizer into a mechanism for training a nested family of subnetworks.
  We retain OD's nested subnetwork family and change which parameters receive updates. Selecting width \(k\) updates only the parameters that width \(k\) adds to width \(k-1\).
  A close predecessor is nested dropout's unit sweeping~\citep[Section~4.1]{pmlr-v32-rippel14}. Nested dropout's unit sweeping freezes ordered representation units once they converge and omits their gradients to help train later units. Staged Frozen OD shares this freezing principle. Nested dropout applies its ordered mask to the representation layer, including in deep autoencoders. Here, we define parameter rings across the layers of OD's nested subnetworks.

  We study both sequential and random-width ring updates. In the federated setting, clients send these updates to the server for aggregation. These update rules, their analysis, and their evaluation form the focus of this work. 
  Progressive freezing methods such as FreezeOut~\citep{brock2017freezeout} exclude already-trained layers from the backward pass to accelerate training, freezing along depth, whereas we freeze along width. ProgFed~\citep{wang2022progfed} also trains the network progressively along depth. In addition, freezing was used in FedPart~\citep{wang2024go} and SLT~\citep{pfeiffer2023aggregating}, where authors have used partial update and network freezing, but they are doing it vertically along the layers, in the same way as greedy layer-wise training~\citep{bengio2006greedy} does, and not horizontally across all layers. In particular, they freeze whole layers and train the remaining ones layer by layer, so the trained model is not a family of nested subnetworks.

  The idea of width freezing in federated learning already appeared in FedResCuE~\citep{zhu2022resilient}, which supports the importance of our result. There, the authors mitigate the problem of unreliable connections, which cause parts of the clients' models to be poorly initialized. Hence, they use a practical freezing technique so that the poorly initialized parts do not affect the core submodel. However, they do not study why this actually helps, and their federated algorithm still communicates whole submodels.

  Because each incremental block is optimized while the remaining coordinates are frozen, our update can be read as a form of block coordinate descent~\citep{wright2015coordinate, richtarik2016optimal, gorbunov2020unified}, which also motivates the use of block-specific step sizes.

  Finally, freezing most parameters and training only a small, newly introduced subset is the main principle of parameter-efficient fine-tuning, e.g., LoRA~\citep{hu2022lora}, which we adopt in our federated fine-tuning experiments.
  Federated LoRA fine-tuning is an active research direction: FedIT~\citep{zhang2024towards} is a standard baseline, and FlexLoRA~\citep{bai2024federated} lets clients train LoRA adapters of different ranks.
  Another close predecessor is DyLoRA~\citep{valipour2023dylora}, which is a non-federated algorithm that applies nested dropout to the rank of LoRA adapters. Its ``frozen'' mode updates only the row and column of the sampled rank, so on a two-layer bottleneck such as LoRA, it is Frozen OD with one rank per width.

% !TEX root = ../main.tex

\section{Frozen Ordered Dropout}
\label{sec:method}
  We start this section with a recap of the standard Ordered Dropout (OD) and its federated training algorithm, FjORD, and introduce the notation used to formalize Staged Frozen OD.
  We consider a model (neural network) with \( L \) layers, and let \( C_l \) denote the number of output neurons in layer \( l \). In the following, we describe how OD applies to a fully connected layer. The same construction applies to convolutional layers.
  Consider a set of ordered width multipliers \( \PC = \{ p_1, \ldots, p_K \} \) with \( 0 < p_1 < \cdots < p_K = 1 \).
  Each multiplier \( p_i \) selects a subnetwork of the full model that uses the first \( C_l^{(i)}~=~\lceil p_i C_l \rceil \) neurons of each layer.
  Thus, smaller subnetworks are nested prefixes of larger ones. We define the \textit{active} set of neurons as \( A_i^l = \{1, \ldots, C_l^{(i)}\} \), with \( A_0^l = \emptyset \), and the newly introduced block as \( B_i^l = A_i^l \setminus A_{i-1}^l \).
  We illustrate the three types of parameters (frozen, trainable, inactive) in Figure~\ref{fig:frozen_od_diagram}.

\subsection{Motivation}
  In Ordered Dropout, all parameters of the chosen subnetwork are updated during training.
  Consequently, when a client trains a subnetwork of width \( p_i \), every parameter contained in the subnetwork induced by \( A_i^l \) receives gradient updates.
  %%%
  Therefore, the parameters of the smallest subnetwork are updated by every client, whereas the parameters introduced at larger widths are updated only by the few clients that can afford them. This creates an imbalance between the two ends of the model. Long after the smallest subnetwork has been trained well, gradients coming from wider subnetworks keep moving its parameters, possibly in a direction that is suboptimal for the smallest width itself.
  %%%
  To address this issue, we study Frozen Ordered Dropout (Frozen OD) and Staged Frozen Ordered Dropout (Staged Frozen OD). Both use the ring update defined below.

\subsection{Frozen OD and Staged Frozen OD}

% \eduard{Please, add a pseudocode of the method (here or to the appendix).}
  \paragraph{Frozen OD} (Algorithm~\ref{alg:ordered_dropout})
  keeps the same ordered architecture and forward pass as OD, but splits the \emph{active} parameters (those within the chosen width) into \emph{trainable} ones, which receive updates, and \emph{frozen} ones, which are used only in the forward pass.

  % %
  
  % Both algorithms keep the same ordered architecture and forward pass as OD, but separates \emph{active} parameters (those within the chosen width) into  \emph{trainable} and \emph{frozen} parameters (those that actually receive updates).
   
  Specifically, for a subnetwork of width \( p_i \) chosen at the current step, the forward pass is computed with the full prefix \( A_i^l \) at every layer.
  However, during backpropagation, only the parameters newly introduced at width \(p_i\) are updated, while those inherited from smaller widths are frozen.
  Each width keeps its own normalization statistics, updated only when it is trained, so smaller subnetworks' outputs are preserved exactly.
  Consider a fully connected layer with weight matrix \( W_l \in \R^{C_l \times C_{l-1}} \), whose entry \( (u,v) \) is the weight connecting input neuron \( v \) to output neuron \( u \).
  At width \( p_i \), OD trains every entry whose output and input neurons are both active, that is, the set of index pairs
  \begin{equation*}
    \AC_l^{(i)}
    =
    A_i^l \times A_i^{l-1}
    =
    \{ (u,v)\colon u \in A_i^l, \ v \in A_i^{l-1} \},
  \end{equation*}
  whereas Frozen OD trains only the entries that are present at width \( p_i \) but absent at width \( p_{i-1} \). We call this set the \emph{ring} added at width \( p_i \):
  \begin{equation*}
    \TC_l^{(i)}=
    \AC_l^{(i)} \setminus \AC_l^{(i-1)} =
    \left( B_i^l \times A_i^{l-1} \right)
    \cup
    \left( A_{i-1}^l \times B_i^{l-1} \right).
  \end{equation*}
  The first set consists of the incoming weights of the newly added output neurons \( B_i^l \), while the second holds the connections from the newly added input neurons \( B_i^{l-1} \) to the previously existing output neurons \( A_{i-1}^l \).
  Every entry outside \( \TC_l^{(i)} \) is kept frozen during backpropagation.
  This update rule can be implemented in two ways. The first is to exclude the frozen parameters from the optimization, thereby using a separate optimizer for each width. The second is to apply an explicit binary mask to gradients, momentum buffers, and weight decay terms before the optimizer step. 

  \paragraph{Staged Frozen OD} (Algorithm~\ref{alg:staged_ordered_dropout}) differs from Frozen OD only in how the width is selected.
  Unlike OD, the frozen update never modifies the parameters of smaller subnetworks, so once a width-\( p_i \) model has been trained, it stays fixed while the larger models are trained.
  This allows us to optimize the subnetworks one after another. We first train the smallest model until a convergence criterion is satisfied, then activate the next block, and continue training only the newly introduced parameters.
  Each newly activated block is then optimized against an already converged smaller subnetwork rather than one that is still changing.

  Frozen OD, in contrast, samples the width at random, as OD does.
  It can be viewed as a practical approximation of Staged Frozen OD when there are insufficient resources to train each stage until a convergence criterion is satisfied.
  However, as we will see in Section~\ref{sec:properties_and_main_results}, Staged Frozen OD is easier to analyze.

\section{Frozen FjORD}
\label{sec:staged_frozen_fjord}
  Frozen OD also scales to the federated setup. The ring update leaves the smaller subnetworks unchanged there as well, so we again end up with two algorithms, Frozen FjORD and Staged Frozen FjORD.

  \paragraph{Frozen FjORD} follows FjORD (Algorithm~\ref{alg:fjord}), except that a client draws one width per round and trains only the ring added at this width. Let \( \theta_k \) denote the parameters of the rings added at width \( p_k \).
  A local step of a client at width \( p_k \) is the Frozen OD update of Algorithm~\ref{alg:ordered_dropout},
  \begin{equation*}
    \theta_k
    \gets
    \theta_k
    -
    \eta \nabla_{\theta_k} \widehat L_k(\theta;\mathcal B),
  \end{equation*}
  where \( \mathcal B \) is a minibatch of the client's data and \( \eta \) is the local learning rate.
  The other parameters stay frozen, although they are still used to compute the client loss.

\paragraph{Server aggregation.}
  A client updates only a small part of the model, so it sends only its trainable parameters to the server, and the server aggregates only those.
  Each coordinate is averaged over the selected clients that train it, weighted by their number of local examples, and stays unchanged if no selected client trains it. The exact rule is given in Appendix~\ref{app:algorithms}.
  This changes how the training signal is distributed across the model. In OD, the parameters of a width-\( p_i \) subnetwork are updated not only when width \( p_i \) is selected, but also whenever any larger width \( p_j > p_i \) is selected, because they belong to the prefix of every such subnetwork.
  In Frozen OD and its staged version, the ring added at width \( p_i \) is updated only by the clients that select this width, and no larger width contributes to it.

  \paragraph{Staged Frozen FjORD} (Algorithm~\ref{alg:staged_frozen_fjord}) differs from Frozen FjORD only in how the width is selected.
  All clients train the ring of the same width \( p_k \), and the server moves to the next width once a convergence criterion is satisfied.
  Clients that cannot afford width \( p_k \) do not take part in this stage.

\begin{algorithm}[t!]
\caption{Staged Frozen FjORD}
\label{alg:staged_frozen_fjord}
\small
\begin{algorithmic}[1]
\Require Blocks $\theta=(\theta_1,\ldots,\theta_K)$, clients
  $\mathcal C=\{(\mathcal D_c,p_{\max}^c)\}$,
  rounds $T$, local steps $E$, learning rates $\{\eta_k\}$,
  criterion $\operatorname{Conv}$
\State $k\gets1$, $\eta\gets\eta_1$
\For{$t=0,\ldots,T$}
  \State $\SC_t\gets\operatorname{Sample}
    (\{c\in\mathcal C:p_{\max}^c\geq p_k\})$
  \ForAll{$c\in\SC_t$ \textbf{in parallel}}
    \State Server sends $\theta_k$ to clients
      \Comment{block only}
    \State $\displaystyle
      \theta_k^c\gets
      \operatorname{ClientUpdate}_k
      (F_k,\theta_{1:k},\mathcal D_c,E,\eta)$
    \State Client sends $\theta_k^c$
          \Comment{block only}
  \EndFor
  \State $\displaystyle
    \theta_k\gets
    \operatorname{AGG}
    (\{\theta_k^c:c\in\SC_t\})$
  \If{$k<K$ \textbf{and} $\operatorname{Conv}(F_k)$}
    \State Server sends $\theta_k$ to all clients
    \State $k\gets k+1$,  $\eta\gets\eta_k$
  \EndIf
\EndFor
\State \Return $\theta$
\end{algorithmic}
\end{algorithm}

\paragraph{Communication and memory.}
  At stage \( k \), the prefix of width \( p_{k-1} \) is frozen and already stored on the clients, so the server and the clients exchange only the ring added at width \( p_k \).
  For a fully connected layer, ignoring rounding, this ring holds a \( 1 - (p_{k-1}/p_k)^2 \) fraction of the parameters that FjORD sends at this width, with \( p_0 = 0 \).
  The same fraction applies to gradients and optimizer states, which a client keeps only for the ring, although it still stores the whole prefix for the forward pass (see Appendix~\ref{sec:appendix_additional_properties}).

% !TEX root = ../main.tex

\section{Convergence Analysis}
\label{sec:properties_and_main_results}
  In this section, we analyze centralized versions of OD and Staged Frozen OD using exact gradients of the width losses. OD samples a width at each iteration and uses the full gradient of the selected loss, while each stage of Staged Frozen OD performs projected gradient updates. The bounds therefore do not directly cover the minibatch and federated implementations. We present simplified bounds here and defer the full statements and proofs to Appendix~\ref{sec:optimization_complexity}.
  % In this section, we analyze Staged Frozen OD in a linear SVD setting. We state the assumptions and a simplified form of our main complexity result in the main text, and defer the full statements, constants, and proofs to the Appendix, together with the communication benefit over FjORD and the memory needed to store optimizer states.

\paragraph{Setup.}
  We consider a network \( F(x;\theta) \) with parameter blocks \( \theta = (\theta_1, \theta_2, \dots, \theta_K) \), trained with Ordered Dropout. The width-\( k \) subnetwork \( F_k \) uses only the first \( k \) blocks, $\theta_1, \theta_2, \dots, \theta_k$.
  % We consider the problem of recovering a linear transformation of the inputs.
  % Let inputs \( x \) be drawn uniformly from the unit ball in \( \R^n \). The targets are given by \( Ax \) with a matrix \( A \in~\R^{m\times n} \). We assume that the matrix has distinct singular values \( \sigma_1>\cdots>\sigma_K \geq 0 \), where \( K=~\min\{m,n\} \).
    %
  % Our goal is to recover \( A \). As a model, we use a two-layer linear network \( F(x;\theta)=UV^\top x \) with \( \theta = \{U, V \} \), and train it with Ordered Dropout. Here the width-\( k \) subnetwork \( F_k \) keeps the first \( k \) hidden neurons.
  %
  Sampling the width uniformly gives
  \begin{equation*}
    \mathcal L(\theta)
    =
    \frac{1}{K}\sum_{k=1}^{K} L_k(\theta),
    \;\;
    L_k(\theta)
    =
    \mathbb{E}_{x,y} l(F_k(x;\theta), y),
  \end{equation*}
  where $l$ is the loss that we optimize.
  Let \( \gamma_k \) be a smoothness constant of the width-\( k \) loss \( L_k \), and write \( \gamma=\tfrac{1}{K}\sum_k \gamma_k \) and \( \gamma_{\max}=\max_k \gamma_k \).
  The width-gradient disagreement captures the variance introduced by width sampling
  \begin{equation*}
    D(\theta)
    =
    \frac{1}{K}\sum_{k=1}^{K}
    \left\| \nabla L_k(\theta)-\nabla \mathcal L(\theta) \right\|_2^2 .
  \end{equation*}
  This quantity separates the two methods. OD draws a width at every step and pays for \( D(\theta) \) in its rate, whereas the stages of Staged Frozen OD are deterministic and have no sampling variance; there, disagreement between widths enters through the constant \( \delta \) of Assumption~\ref{ass:frozen-gradient-mismatch}. The price depends on how \( D(\theta) \) is controlled, so we consider 2 cases.
  \begin{assumption}[Expected smoothness]
  \label{ass:od-expected-smoothness}
    Following Assumption~2 of~\citet{khaled2022better}, there are constants \( A_{\mathrm{ES}}, B_{\mathrm{ES}}, C_{\mathrm{ES}} \ge 0 \) such that, for every \( \theta \) in the parameter region,
    \begin{equation*}
      \begin{aligned}
        \mathbb{E}\left[\left\| \nabla L_{k_t}(\theta) \right\|_2^2\right]
        \le{}&
        2A_{\mathrm{ES}}\left( \mathcal L(\theta) - \inf_\theta \mathcal L(\theta) \right)\\
        &+ B_{\mathrm{ES}} \left\| \nabla \mathcal L(\theta) \right\|_2^2
        + C_{\mathrm{ES}}.
      \end{aligned}
    \end{equation*}
  \end{assumption}

  For globally smooth width losses with finite lower bounds, uniform sampling gives Assumption~\ref{ass:od-expected-smoothness} with \( A_{\mathrm{ES}}=\gamma_{\max} \), \( B_{\mathrm{ES}}=0 \), and \( C_{\mathrm{ES}}=2\gamma_{\max}\Delta_{\inf}^{\mathrm{OD}} \), where
  \begin{equation*}
    \Delta_{\inf}^{\mathrm{OD}}
    =\inf_\theta\mathcal L(\theta)-\frac1K\sum_{k=1}^{K}\inf_\theta L_k(\theta)\geq0.
  \end{equation*}
  If one parameter vector minimizes every width loss, then \( \Delta_{\inf}^{\mathrm{OD}}=0 \) by Lemma~\ref{lem:od-zero-residual}. A common minimizer is an additional assumption, which is not always implied.
  
  % The next two assumptions instead control \( D(\theta) \) directly.
  % \eduard{Please, add the precise reference to the result from the appendix.}
  % \begin{assumption}[Relative disagreement]
  % \label{ass:od-relative-disagreement}
  % There is a constant \( \rho \ge 0 \) such that \( D(\theta_t) \le \rho \left\| \nabla \mathcal L(\theta_t) \right\|_2^2 \) almost surely at every iteration \( t \).
  % \end{assumption}
  \begin{assumption}[Bounded disagreement]
    \label{ass:od-bounded-disagreement}
    There is a constant \( \varrho \ge 0 \) such that \( D(\theta^t) \le \varrho \) almost surely at every iteration \( t \).
  \end{assumption}

  % Assumption~\ref{ass:od-relative-disagreement} is the stronger of the two, since it forces the widths to agree whenever the averaged gradient is small. Assumption~\ref{ass:od-bounded-disagreement} only caps the disagreement and lets it stay bounded away from zero near a stationary point.
  The staged method needs a condition of a different kind, on how strongly the losses of the wider models still pull on the blocks that are already frozen.

  \begin{assumption}[Bounded stage-to-final gradient mismatch]
  \label{ass:frozen-gradient-mismatch}
    Let $w_k=\frac{K-k+1}{K}$. There is a constant $\delta\geq0$ such that, for every choice of the
    stage budgets, the final model $\theta^K$ of Staged Frozen OD satisfies
    \begin{equation}
      \sum_{k=1}^{K}
      \left\lVert
          \nabla_{\theta_k} \mathcal L(\theta^K)
          -
          w_k \nabla_{\theta_k} L_k(\theta^K)
      \right\rVert_2^2
      \leq
      \delta^2.
      \label{eq:frozen-gradient-mismatch}
    \end{equation}
  \end{assumption}
  Since $\nabla_{\theta_k}\mathcal L - w_k\nabla_{\theta_k}L_k = \frac1K\sum_{i>k}\left(\nabla_{\theta_k}L_i-\nabla_{\theta_k}L_k\right)$, the constant $\delta$ bounds how much the wider losses would still move the already frozen blocks at the output.

\paragraph{Stationarity-complexity bounds.}
    The next theorem gives sufficient numbers of updates for OD and Staged Frozen OD in the centralized setting.
  % Two effects separate the methods. Freezing replaces each curvature constant by the no-larger restricted one, and the deterministic stages remove the effect of the initialization error of the first layers. The following result makes the counts explicit.
  \begin{theorem}[Sufficient number of updates]
  \label{thm:complexity_informal}
    Assume that each \( \nabla L_k \) is \( \gamma_k \)-Lipschitz on a convex region containing all iterates, and let \( \Delta_{\mathrm{OD}}=\mathcal L(\theta^0)-\inf_\theta \mathcal L(\theta) \). Consider the centralized procedures of OD and Staged Frozen OD, with exact gradients of the width losses and the step sizes stated in the appendix. For Staged Frozen OD, each stage selects the iterate with the smallest norm of the restricted gradient~\eqref{eq:frozen-stage-gradient}. Then the following bounds hold.
    % With the step sizes specified in the Appendix, the following holds.
    \begin{enumerate}
      \item Under Assumption~\ref{ass:od-expected-smoothness} and the assumption that the width losses share a minimizer, OD reaches \( \min_{t<T}\mathbb{E}\|\nabla \mathcal L(\theta^t)\|_2^2\le\varepsilon^2 \) after \( T=O\!\left(1+\Delta_{\mathrm{OD}}(\Delta_{\mathrm{OD}}+\Delta_{\inf}^{\mathrm{OD}})\gamma\gamma_{\max}\varepsilon^{-4}\right) \) updates (Proposition~\ref{prop:od-expected-smoothness-app}).
      % With a common minimizer, \( \Delta_{\inf}^{\mathrm{OD}}=0 \).

      \item Under Assumption~\ref{ass:od-bounded-disagreement}, the same guarantee holds after \( T=O\!\left(1+\Delta_{\mathrm{OD}}\gamma_{\max}\varepsilon^{-2}+\Delta_{\mathrm{OD}}\gamma\varrho\varepsilon^{-4}\right) \) updates (Proposition~\ref{prop:od-bounded-disagreement}).
      % \item Under Assumption~\ref{ass:od-relative-disagreement}, it holds after \( T=\tfrac{2\Delta_{\mathrm{OD}}}{\varepsilon^{2}}\max\{\gamma_{\max},(1+\rho)\gamma\} \) updates.

      \item Under Assumption~\ref{ass:frozen-gradient-mismatch}, for any \( \varepsilon>\delta \), Staged Frozen OD reaches \( \|\nabla \mathcal L(\theta^K)\|_2\le\varepsilon \) after at most \( K+2C_{\mathrm{fr}}^{2}(\varepsilon-\delta)^{-2} \) updates in total (Proposition~\ref{prop:frozen-main-gradient-complexity}), where \( C_{\mathrm{fr}}=\sum_{k}w_k\sqrt{\gamma_k\Delta_k} \) and \( \Delta_k \) is the initial gap of stage \( k \).
    \end{enumerate}
  \end{theorem}

  \begin{table}[!ht]
    \centering
    \small
    \caption{Sufficient number of updates to reach \( \varepsilon \)-stationarity: \( \min_{t}\mathbb{E}\|\nabla \mathcal L(\theta^t)\|_2^2\le\varepsilon^2 \) for OD, and \( \|\nabla \mathcal L(\theta^K)\|_2\le\varepsilon \) with \( \varepsilon>\delta \) for Staged Frozen OD. The notation is that of Theorem~\ref{thm:complexity_informal}.}
    \label{tab:complexity}
    \resizebox{\columnwidth}{!}{%
    \begin{tabular}{@{}llc@{}}
        \toprule
        Method & Assumption & Sufficient updates \\
        \midrule
        OD
            & \shortstack[l]{Globally smooth losses\\ with finite lower bounds}
            & \( O\left(1+\dfrac{\Delta_{\mathrm{OD}}(\Delta_{\mathrm{OD}}+\Delta_{\inf}^{\mathrm{OD}})\gamma\gamma_{\max}}{\varepsilon^4}\right) \) \\[1.2ex]
        OD
            & \shortstack[l]{Bounded disagreement\\ (Assumption~\ref{ass:od-bounded-disagreement})}
            & \( \begin{gathered} O\bigl(1+\Delta_{\mathrm{OD}}\gamma_{\max}\varepsilon^{-2}{}+\Delta_{\mathrm{OD}}\gamma\varrho\varepsilon^{-4}\bigr) \end{gathered} \) \\[1.2ex]
        % OD
        %     & \shortstack[l]{Relative disagreement\\ (Assumption~\ref{ass:od-relative-disagreement})}
        %     & \( \dfrac{2\Delta_{\mathrm{OD}}}{\varepsilon^2}\max\{\gamma_{\max},(1+\rho)\gamma\} \) \\[1.6ex]
        \shortstack[l]{Staged\\ Frozen OD}
            & \shortstack[l]{Bounded stage-to-final gradient mismatch\\ (Assumption~\ref{ass:frozen-gradient-mismatch})}
            & \( O\left(K+\frac{C_{\mathrm{fr}}^2}{(\varepsilon-\delta)^2}\right) \) \\
        \bottomrule
    \end{tabular}%
    }
  \end{table}

  Table~\ref{tab:complexity} collects these counts side by side.
    Under bounded disagreement, the OD bound contains both an $\varepsilon^{-2}$ term and a $\varrho\varepsilon^{-4}$ term. With zero disagreement, it reduces to $O(\varepsilon^{-2})$. An $O(\varepsilon^{-2})$ staged bound also needs stage-gap bounds that do not depend on the budgets or $\varepsilon$, and $\delta \leq c\varepsilon$ for a fixed $0 \leq c < 1$. In particular, $\delta$ is a stationarity floor: the staged bound gives no guarantee for $\varepsilon\leq\delta$. These are sufficient bounds under different assumptions. They do not prove that Staged Frozen OD converges faster than OD.
  % Under the stronger relative-disagreement condition, the picture changes. Assumption~\ref{ass:od-relative-disagreement} forces the width gradients to agree whenever the averaged gradient is small, which is exactly the situation in which prefix drift is least harmful, and OD then also attains an \( O(\varepsilon^{-2}) \) rate. Here, the two bounds are of the same order, and the comparison rests on problem-dependent constants, so we do not claim an advantage for Staged Frozen OD. What the freezing rule still provides is the block-specific step size discussed above, since \( \gamma_k^{\mathrm{fr}}\le\gamma_k \) holds under every disagreement condition.

  % \eduard{We should be more careful in our claim: the conclusion above is valid only for $\delta \leq c\varepsilon$ for some $0 \leq c < 1$. That is, the method converges only to some error floor (we should also add it explicitly that the result holds only when $\delta < \varepsilon$).}

% Besides, Frozen methods have another advantage. In particular, freezing can additionally allow larger steps by exploiting the curvature of the newly introduced parameter block, as discussed next.
% freezing replaces each curvature constant by the no-larger restricted one and this effect we discuss in the next paragraph.

\paragraph{Block curvature and step sizes.} At stage $k$, Staged Frozen OD updates only the newly introduced parameter block. Let $\gamma_k^{\mathrm{fr}}>0$ be a uniform Lipschitz constant for the gradient of $\mathcal L_k$ with respect to this block, with the remaining parameters fixed, over the relevant convex parameter region. Since $\mathcal L_k$ is $\gamma_k$-smooth on this region, the restricted constant can be chosen to satisfy $\gamma_k^{\mathrm{fr}}\le\gamma_k$. For twice-differentiable losses, this follows from the fact that the block Hessian is a principal submatrix of the full Hessian and has no larger operator norm, with both bounds taken uniformly over the region.

Provided the update segments remain within this region, the standard descent lemma permits a block step size $\eta_k=1/\gamma_k^{\mathrm{fr}}$. When $\gamma_k^{\mathrm{fr}}<\gamma_k$, this permits a larger step than the sufficient full-prefix step $1/\gamma_k$ for the same width loss. Thus, freezing can exploit lower curvature in the newly introduced block. The complexity bounds stated above retain the full-width constants $\gamma_k$.

\section{Experiments}
\label{sec:experiments}
  We test Frozen OD and Staged Frozen OD on a synthetic task and their federated versions on image and text data.

\subsection{Synthetic Experiment}
  As a synthetic experiment, we recover the low-rank structure of linearly generated data. The data are \( x_i = A z_i \in \R^d \), \( i=1,\dots,n \), where the latent variables \( z_i \in \R^d \) are sampled uniformly from the unit ball. The matrix \( A \in \R^{d \times d} \), \( d=5 \), has singular values \( (15, 4, 2, 1, 0) \).

  \begin{figure}[t!]
    \centering
    \includegraphics[width=0.8\linewidth]{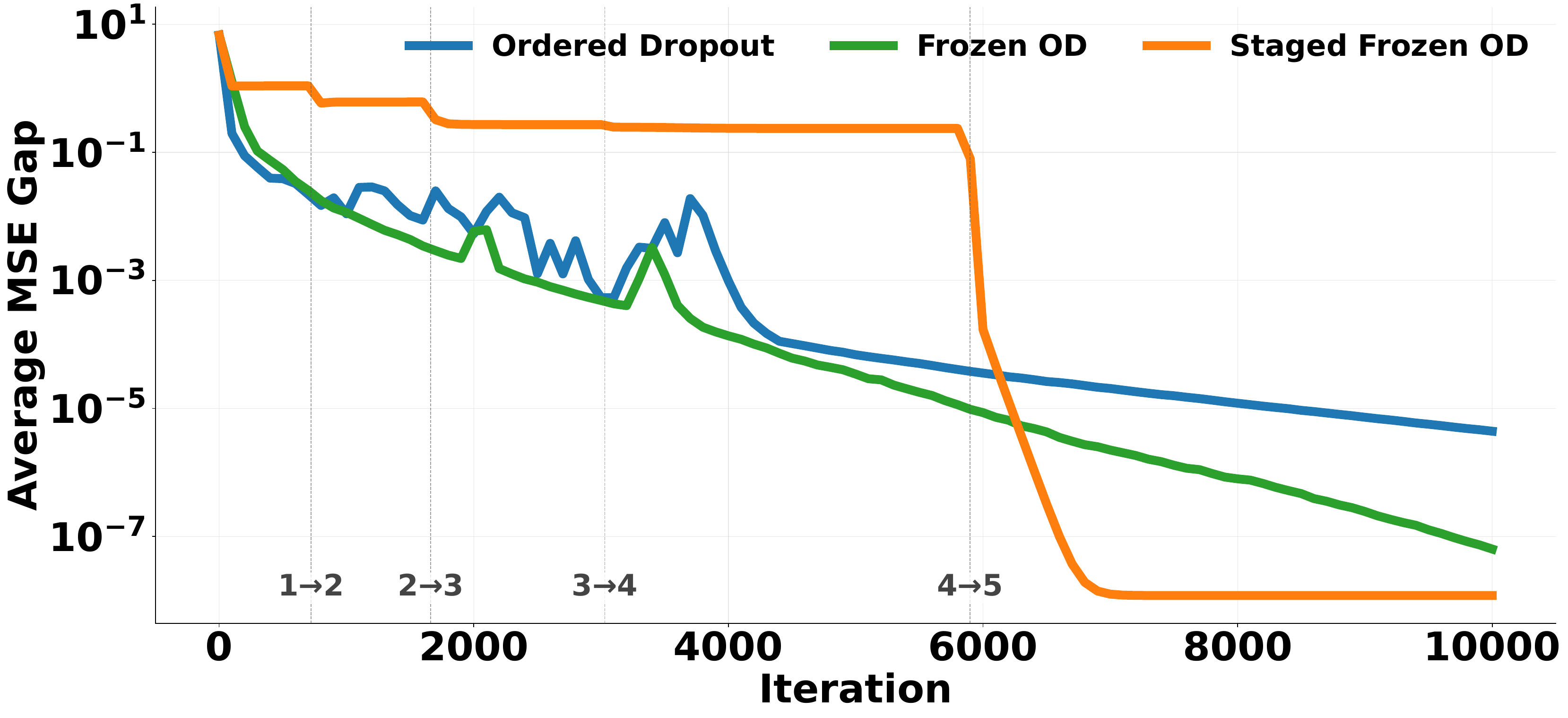}
    \caption{Average reconstruction gap of the linear autoencoder trained with Ordered Dropout, Frozen OD, and Staged Frozen OD. The dashed lines mark the width transitions of Staged Frozen OD.}
    \label{fig:sythetic_best_average}
  \end{figure}

  We fit a linear autoencoder with \( K=d \) hidden units. Let \( u_j \in \R^d \) and \( v_j \in \R^d \) denote the input and output weights of hidden unit \( j \). The reconstruction produced by the first \( k \) hidden units is \( F_k(x; \theta) = \sum_{j=1}^k v_j u_j^\top x \).
  For each \( k \), our goal is to minimize the reconstruction loss
  \begin{equation}
  	\!\!\! L_k(\theta) = \frac{1}{nd} \sum_{i=1}^n \| x_i - F_k(x_i; \theta) \|_2^2, \;\; L = \frac{1}{K} \sum_{k=1}^K L_k.
  \label{eq:synthetic_objective}
  \end{equation}
  Since \( F_k \) is a linear map of rank at most \( k \), the Eckart-Young theorem~\citep{eckart1936approximation} tells us that the minimum of \( L_k \) over all such maps is attained by the rank-\( k \) truncated SVD of the data matrix.
  We use these SVD solutions as the ground truth.

  We train the autoencoder with three methods.
  Ordered Dropout samples \( k \) at random at every step and minimizes~\eqref{eq:synthetic_objective} by updating the whole width-\( k \) prefix.
  Frozen OD also samples \( k \) at random but updates only the parameters newly introduced at width \( k \).
  Staged Frozen OD goes through the widths in order and moves to the next one once the change of the loss between two consecutive iterations stays below \( 10^{-10} \) for 10 consecutive iterations.
  Ordered Dropout uses one tuned learning rate, Frozen OD one per width, and Staged Frozen OD sets the rate of each stage from the curvature of the block it updates (Appendix~\ref{app:synthetic_lr_tuning}).
  We compare the methods by their \emph{reconstruction gap}. With \( L_k^\star \) the loss of the rank-\( k \) truncated SVD solution, the gap at width \( k \) is \( \mathrm{GAP}_k(\theta) = L_k(\theta) - L_k^\star \), and \( \mathrm{GAP}(\theta) = \frac{1}{K}\sum_{k=1}^K \mathrm{GAP}_k(\theta) \) is its average over the widths.

  \begin{figure*}[t!]
    \centering
    \includegraphics[width=\linewidth]{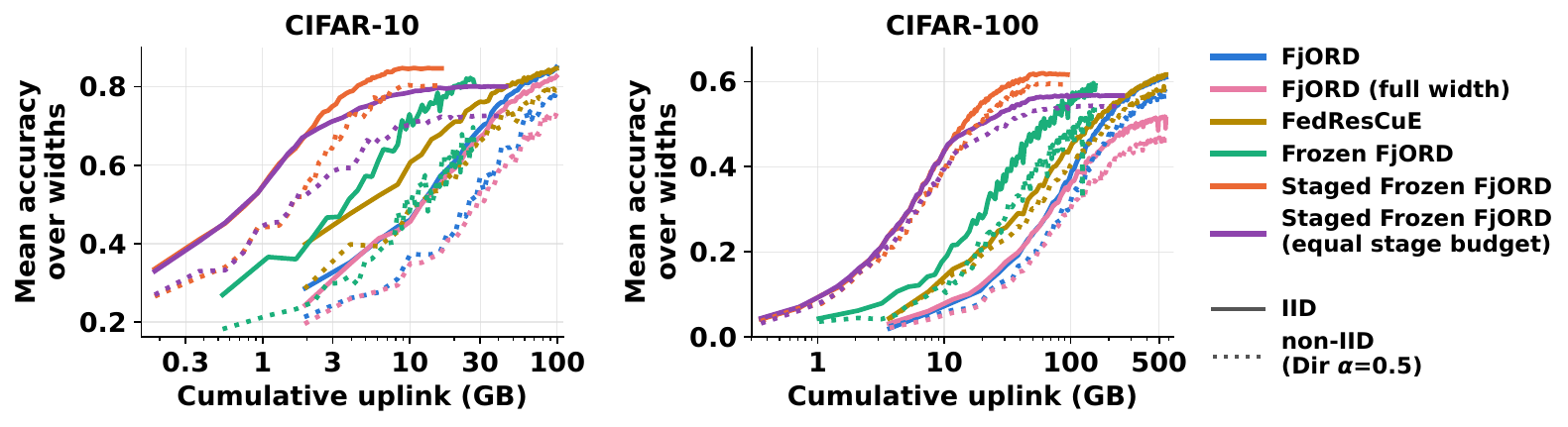}
    \caption{
        Test accuracy averaged over the five widths against the cumulative uplink of all clients, on CIFAR-10 and CIFAR-100. Mean over three random seeds. For a staged method, a width whose stage has not started is scored with the widest width trained so far.
    }
    \label{fig:mean_accuracy_vs_uplink}
  \end{figure*}

\paragraph{Results.}
  Figure~\ref{fig:sythetic_best_average} shows the average reconstruction gap of the three methods.
  Early in training, Ordered Dropout and Frozen OD are ahead, because they train all widths from the start, whereas Staged Frozen OD begins with the smallest width and still has a large error at the wider ones.
  Once it has gone through its stages, Staged Frozen OD is ahead of both by a large margin.
  Frozen OD also ends below Ordered Dropout. This supports our motivation that gradients from different widths may conflict and slow down convergence.
  The gap at each width is shown in Figure~\ref{fig:multiple_seeds_sythetic_all_k}.

  Next, we look at the curvature of the loss. Let \( H_k \) be the Hessian of \( L_k \) with respect to the parameters that a method updates at width \( k \). These are the prefix \( \theta_{1:k} = (\theta_1, \dots, \theta_k) \) for Ordered Dropout and the block \( \theta_k \) for Frozen OD and Staged Frozen OD.
  The largest eigenvalue of \( H_k \) limits the learning rate (Figure~\ref{fig:curvature_synthetic}).
  For Ordered Dropout, we observe that the largest eigenvalue grows with the width, so the larger widths bound the learning rate.
  Frozen OD and Staged Frozen OD show the opposite.
  The largest eigenvalue is highest at width \( 1 \) and smaller for the wider blocks, which allows larger learning rates at larger widths.

\subsection{Federated Image Classification}
  We now turn to the federated setting, where 100 clients jointly train an image classifier. We consider two tasks: ResNet-18~\citep{he2016deep} on CIFAR-10~\citep{krizhevsky2009learning}, trained for 500 communication rounds, and ResNet-34 on CIFAR-100, trained for 1500 rounds.

  We use two data splits. In the IID split, every client holds 500 randomly assigned training examples. In the non-IID split, the examples of each class are spread over the clients with proportions drawn from a Dirichlet distribution with \( \alpha = 0.5 \)~\citep{li2022federated}, so clients differ both in class balance and in size (169 to 1027 examples on CIFAR-10 and 350 to 595 on CIFAR-100).
  The clients also differ in compute. The model has five nested widths, given by the multipliers \( p \in \{0.2, 0.4, 0.6, 0.8, 1.0\} \), and client \( c \) can train at most width \( p^c_{\max} \), with 20 clients at each of the five levels. A client can therefore take part in any round that trains a width \( p \leq p^c_{\max} \).

  We compare six methods, each sampling 10 eligible clients per round. In FjORD~\citep{horvath2021fjord} (Algorithm~\ref{alg:fjord}), a client samples a width \( p \leq p^c_{\max} \) uniformly for every local batch, while FjORD (full width) trains each client only at \( p^c_{\max} \). In FedResCuE~\citep{zhu2022resilient}, a client trains all widths \( p \leq p^c_{\max} \) on every local batch. It updates the parameters added at each width in increasing order with a self-distillation loss and then updates its whole width-\( p^c_{\max} \) model. This takes up to six gradient steps per batch, against one for the other methods, and the client uploads the same subnetwork as in FjORD. In Frozen FjORD, a client draws one width per round and trains only its ring. Staged Frozen FjORD trains the widths in increasing order, sampling only clients that can train the current width, with two rules for ending a stage. The equal-stage-budget variant gives every width the same number of rounds. The main variant gives most of the rounds to the smallest width. We study these stage lengths with a sweep (Appendix~\ref{app:stage_lengths}) and show figures for the best one.

  We measure communication as the total number of bytes uploaded by the clients, where each client sends only the part of the model it has trained. We perform learning rate tuning for all methods and report the results in Appendix~\ref{app:experiments}.

\paragraph{CIFAR-10.}
  Figure~\ref{fig:mean_accuracy_vs_uplink} (left) shows the accuracy averaged over the five widths against the communication cost.
  Frozen FjORD already outperforms FjORD at equal uplink on both the IID and the non-IID split.
  On the IID split, it reaches an average accuracy of \(80\%\) after \(20\)~GB, whereas FjORD and FjORD (full width) need \(58\)~GB and \(69\)~GB.

  Staged Frozen FjORD is even faster. It reaches \(80\%\) after only \(4\)~GB and its best value of \(\mathbf{84.8\%}\) after \(\mathbf{9}\)~GB, while FjORD needs \(\mathbf{99}\)~GB to reach its best accuracy of \(\mathbf{85.0\%}\).
  FedResCuE converges faster than FjORD but uploads as much per round. It reaches \(80\%\) after \(46\)~GB and ends at \(84.7\%\) after \(99\)~GB.
  On the non-IID split, Staged Frozen FjORD ends at \(80.2\%\), above FjORD at \(79.3\%\) and FedResCuE at \(79.2\%\).

  \begin{table*}[t]
    \centering
    \small
    \caption{Accuracy on the three finance sentiment benchmarks of LoRA trained with FjORD, FedIT, FlexLoRA, FedResCuE, and Staged Frozen FjORD. Standard deviation is computed over three random seeds. Best values are in \textbf{bold}, and second-best are underlined.}
    \label{tab:finance_homogeneous_23gb}
    \setlength{\tabcolsep}{4pt}
    \begin{tabular*}{\textwidth}{@{\extracolsep{\fill}}lcccccccc@{}}
    \toprule
    & Base & FjORD & \multicolumn{2}{c}{FedIT} & \multicolumn{2}{c}{FlexLoRA} & FedResCuE & Staged Frozen \\
    \cmidrule{4-5} \cmidrule{6-7}
    & model & $r=16$ & $r=4$ & $r=16$ & $r=4$ & $r=16$ & $r=16$ & FjORD (ours) \\
    \midrule
    FPB
    & $52.9$
    & $83.5 \pm 2.0$
    & $\mathbf{86.9 \pm 0.4}$
    & $80.6 \pm 3.3$
    & $86.7 \pm 0.3$
    & $71.3 \pm 6.2$
    & $82.9 \pm 3.2$
    & $\underline{86.8 \pm 0.3}$ \\
    FiQA
    & $65.1$
    & $76.0 \pm 7.7$
    & $82.9 \pm 3.0$
    & $77.0 \pm 3.5$
    & $81.5 \pm 3.3$
    & $\mathbf{86.1 \pm 1.3}$
    & $\underline{85.2 \pm 1.4}$
    & $85.1 \pm 1.9$ \\
    TFNS
    & $55.4$
    & $86.2 \pm 0.6$
    & $86.9 \pm 0.6$
    & $82.8 \pm 6.0$
    & $\underline{87.4 \pm 0.7}$
    & $63.7 \pm 5.8$
    & $80.3 \pm 2.6$
    & $\mathbf{87.7 \pm 1.0}$ \\
    \midrule
    Avg.
    & $57.8$
    & $81.9 \pm 3.1$
    & $\underline{85.6 \pm 0.9}$
    & $80.1 \pm 3.2$
    & $85.2 \pm 1.2$
    & $73.7 \pm 3.4$
    & $82.8 \pm 1.7$
    & $\mathbf{86.5 \pm 1.0}$ \\
    \bottomrule
    \end{tabular*}
  \end{table*}

\paragraph{CIFAR-100.}
  Figure~\ref{fig:mean_accuracy_vs_uplink} (right) shows the accuracy averaged over the five widths against the communication cost.
  As on CIFAR-10, Frozen FjORD outperforms FjORD at equal uplink on both splits.
  On the IID split, it reaches an average accuracy of \(50\%\) after \(59\)~GB, whereas FjORD and FjORD (full width) need \(181\)~GB and \(328\)~GB.

  Staged Frozen FjORD is again faster. It reaches \(50\%\) after only \(14\)~GB and its best value of \(\mathbf{62.0\%}\) after \(\mathbf{60}\)~GB, while FjORD needs \(\mathbf{559}\)~GB to reach its best accuracy of \(\mathbf{61.4\%}\).
  Staged Frozen FjORD ends at \(61.7\%\) on the IID split and at \(59.3\%\) on the non-IID split after \(94\)~GB, while FjORD ends at \(61.0\%\) and \(58.3\%\) after \(566\)~GB.
  FedResCuE reaches \(50\%\) on the IID split after \(140\)~GB. It ends at the same accuracy as Staged Frozen FjORD, \(61.7\%\) on the IID split and \(59.3\%\) on the non-IID split, after \(567\)~GB.

  More detailed results for both datasets are given in Appendices~\ref{app:cifar10} and~\ref{app:cifar100}.

\subsection{Federated LoRA Finetuning}
  Finally, we consider a federated text task, namely instruction finetuning of a large language model.
  In this experiment, the nested subnetworks are given by the rank of the LoRA adapters~\citep{hu2022lora}. A width corresponds to an ordered prefix of the adapter rank, and Staged Frozen FjORD trains one such prefix at a time.
  We follow the Finance track of the FlowerTune LLM Leaderboard~\citep{gao2026flowertune}.\footnote{\urlstyle{same}\url{https://flower.ai/benchmarks/llm-leaderboard/finance}} All methods start from the same base model, Qwen2.5-7B, and are trained on the instruction-tuning dataset \texttt{flwrlabs/fingpt-sentiment-train}, partitioned IID across 50 clients.
  In each communication round, 10\% of the clients are selected, and each client finetunes only the LoRA adapter parameters, running 30 local optimization steps with a batch size of 16 and a sequence length of 512.
  We compare Staged Frozen FjORD, which uses rank 16, against FjORD and FedResCuE~\citep{zhu2022resilient} with rank 16, and against two rank-controlled baselines, FedIT~\citep{zhang2024towards} and FlexLoRA~\citep{bai2024federated}, for \(r \in \{4, 16\}\).
  After training is complete, we evaluate each global adapter on three additional finance sentiment classification benchmarks, not used during finetuning. These datasets are the Financial PhraseBank (FPB), FiQA-2018 (FiQA), and Twitter Financial News Sentiment (TFNS), and we report the accuracy for each dataset and their average. All setup details are given in Appendix~\ref{app:lora}.

\paragraph{Results.}
  As in the previous section, what interests us is the accuracy a method reaches for a given communication cost.
  %
  % Hence, in Figure~\ref{fig:finance_homogeneous_accuracy_vs_budget}, we report accuracy as a function of the cumulative number of parameters sent to the server, and 
  In Table~\ref{tab:finance_homogeneous_23gb} we show the best checkpoint results of each method within a budget of 2.3~GB.
  The base model has an average accuracy of only \(57.8\%\), and every federated method improves on it by a large margin.
  Under the communication budget, Staged Frozen FjORD achieves the best average accuracy, \(\mathbf{86.5 \pm 1.0}\%\), over the strongest baseline, FedIT with \(r=4\) (\(85.6 \pm 0.9\%\)).
  It is also the best method on TFNS and the second-best on FPB. On FiQA it is third, \(0.1\) points behind FedResCuE.
  The rank-16 baselines are noticeably weaker. A rank-16 adapter is four times larger than a rank-4 one, so these methods complete fewer rounds before the cap is reached, and both FjORD (\(81.9 \pm 3.1\%\)) and FedIT (\(80.1 \pm 3.2\%\)) stay below their rank-4 counterparts.
  FlexLoRA with rank 16 illustrates this even more clearly. It achieves the best FiQA accuracy among all methods (\(86.1 \pm 1.3\%\)), but it is behind on FPB and TFNS, averaging \(73.7 \pm 3.4\%\).
  FedResCuE also exchanges the whole rank-16 adapter in every round and completes three rounds within the budget. It reaches \(82.8 \pm 1.7\%\), the best average among the rank-16 baselines.

\section{Conclusion}
  % In this paper, we propose a modification of Ordered Dropout, called (Staged) Frozen OD, and its communication-efficient federated instantiation, Frozen FjORD.
  % This modification gives us two things.
  % %
  % First, smaller subnetworks are preserved exactly, so wider updates cannot move them away from the solutions they have already reached.
  % %
  % Second, a single block is never sharper than the entire subnetwork, so we can choose a separate learning rate for each block and take larger steps when the loss is flat.
  % We also compared the stationarity-complexity bounds for Ordered Dropout and Staged Frozen OD.
  % We showed that each stage of Staged Frozen OD is optimized independently and therefore avoids disagreement between gradients of different widths.
  % Under our assumptions, this improves the dependence on \(\varepsilon\) by two powers.

  % Finally, we evaluated our methods on synthetic SVD reconstruction, federated image classification, and federated LoRA finetuning. In all three domains, the frozen variants converge faster under a matched training budget. Moreover, since a client sends only the newly introduced parameters, this speedup also comes at a lower communication cost. On CIFAR-10, we measured a \(70.1\%\) reduction while achieving higher accuracy than FjORD at every stage. On LoRA finetuning, our method reaches the best average accuracy among all baselines under a fixed budget of 2.3~GB.

  We propose modifications of Ordered Dropout, called Frozen OD, its staged version, and their communication-efficient federated forms, Frozen FjORD and Staged Frozen FjORD.
  These modifications give us three things.

  First, the smoothness constant of a single block is no larger than the constant of the subnetwork containing this block, so we can choose a separate learning rate for each block and take larger steps when the loss is flat. We also compare sufficient stationarity-complexity bounds for Ordered Dropout and Staged Frozen OD under different assumptions.

  Second, smaller subnetworks are preserved exactly, so wider updates cannot move them away from the previously learned solutions. Moreover, the staged modification of the algorithm allows us to tune the larger models with respect to better approximation of smaller ones.

  Third, staged modification allows us to exchange not the parameters of full subnetworks between clients, but only of the active block, which reduces the communication cost. 

  Finally, we evaluated our methods on synthetic SVD reconstruction, federated image classification, and federated LoRA fine-tuning. In all three domains, the frozen variants perform better under a communication budget. On CIFAR-10 and CIFAR-100, Staged Frozen FjORD uploads \(83.4\%\) and \(83.3\%\) less than FjORD and is more accurate at every uplink budget up to its own total. With its full budget, FjORD ends \(0.3\) points higher on the IID split of CIFAR-10, and Staged Frozen FjORD ends \(0.6\) to \(0.9\) points higher in the other three settings. In LoRA fine-tuning, our method reaches the best average accuracy among all evaluated methods (86.5\%) under a communication cap of 2.3~GB.


% Optional. Keep the submission accessible (see http://icml.cc/).

% \section*{Software and Data}

% % Do not include URLs that reveal your identity in the submission for review.
% % Provide an anonymous URL or upload code as Supplementary Material on OpenReview.
% \todo[inline]{Software and Data: add an anonymous link to the code, or remove this section.}

% % \section*{Acknowledgements}

% % Acknowledgements should only appear in the accepted version.
% % \textbf{Do not} include acknowledgements in the initial version submitted for blind review.

% \section*{AI Use Statement}

% % Required: describe how AI tools (e.g., LLMs) were used in the research and in preparing the paper.
% \todo[inline]{Required by ICML 2027: fill in the AI Use Statement (a few sentences).}

% \section*{Impact Statement}

% This paper presents work whose goal is to advance the field of Machine
% Learning. There are many potential societal consequences of our work, none
% which we feel must be specifically highlighted here.


\bibliography{refs}
\bibliographystyle{icml2027}

%%%%%%%%%%%%%%%%%%%%%%%%%%%%%%%%%%%%%%%%%%%%%%%%%%%%%%%%%%%%%%%%%%%%%%%%%%%%%%%
%%%%%%%%%%%%%%%%%%%%%%%%%%%%%%%%%%%%%%%%%%%%%%%%%%%%%%%%%%%%%%%%%%%%%%%%%%%%%%%
% APPENDIX
%%%%%%%%%%%%%%%%%%%%%%%%%%%%%%%%%%%%%%%%%%%%%%%%%%%%%%%%%%%%%%%%%%%%%%%%%%%%%%%
%%%%%%%%%%%%%%%%%%%%%%%%%%%%%%%%%%%%%%%%%%%%%%%%%%%%%%%%%%%%%%%%%%%%%%%%%%%%%%%
\newpage
\appendix
\onecolumn % the template allows a one- or two-column appendix
\section{Pseudocode}
\label{app:algorithms}
\begin{algorithm}[h!]
\caption{OD and \textcolor{odgreen}{Frozen OD}}
\label{alg:ordered_dropout}
\small
\begin{algorithmic}[1]
\Require Model $F(x;\theta)$, blocks
  $\theta=(\theta_1,\ldots,\theta_K)$, iterations $T$,
  learning rate $\eta$
\For{$t=0,\ldots,T$}
  \State Sample $k_t\sim\operatorname{Uniform}\{1,\ldots,K\}$
    and a minibatch $\mathcal B_t$
  \State $\widehat L_{k_t}(\theta;\mathcal B_t)
    =\frac{1}{|\mathcal B_t|}
     \sum_{(x,y)\in\mathcal B_t}
     \ell(F_{k_t}(x;\theta),y)$
  \State \textbf{OD:} $\displaystyle
    \theta\gets
    \theta-\eta\nabla_\theta
    \widehat L_{k_t}(\theta;\mathcal B_t)$
  \State \textcolor{odgreen}{\textbf{Frozen OD:} $\displaystyle
    \theta_{k_t}\gets\theta_{k_t}
    -\eta\nabla_{\theta_{k_t}}
    \widehat L_{k_t}(\theta;\mathcal B_t)$}
\EndFor
\State \Return $\theta=(\theta_1,\ldots,\theta_K)$
\end{algorithmic}
\end{algorithm}
\begin{algorithm}[h!]
\caption{Staged Frozen Ordered Dropout}
\label{alg:staged_ordered_dropout}
\small
\begin{algorithmic}[1]
\Require Model $F(x;\theta)$, blocks $\theta^0=(\theta_1^0,\ldots,\theta_K^0)$,
  iterations $T$, learning rates $\{\eta_k\}$,
  criterion $\operatorname{Conv}$
\State $k\gets1$, $\eta\gets\eta_1$
\For{$t=0,\ldots,T$}
  \State Sample a minibatch $\mathcal B_t$
  \State $\widehat L_k(\theta;\mathcal B_t)
    =\frac{1}{|\mathcal B_t|}
     \sum_{(x,y)\in\mathcal B_t}
     \ell(F_k(x;\theta),y)$
    \State {$\displaystyle
      \theta_{k}^{t+1}\gets\theta_{k}^t
      -\eta\nabla_{\theta_{k}}
      \widehat L_{k}(\theta^t;\mathcal B_t)$}
    \State 
    {$\theta_i^{t+1}\gets\theta_i^t$
      for every $i\neq k$}
      \Comment{freeze other blocks}
  \If{$k<K$ \textbf{and} $\operatorname{Conv}(F_k)$}
    \State $k\gets k+1$
    \State $\eta\gets\eta_k$
  \EndIf
\EndFor
\State \Return $\theta^T=(\theta_1^T,\ldots,\theta_K^T)$
\end{algorithmic}
\end{algorithm}

\begin{algorithm}[h!]
\caption{FjORD}
\label{alg:fjord}
\small
\begin{algorithmic}[1]
\Require Blocks $\theta=(\theta_1,\ldots,\theta_K)$, clients
  $\mathcal C=\{(\mathcal D_c,p_{\max}^c)\}$,
  rounds $T$, local steps $E$, learning rate $\eta$
\For{$t=0,\ldots,T-1$}
  \State $\SC_t\gets\operatorname{Sample}(\mathcal C)$
  \ForAll{$c\in\SC_t$ \textbf{in parallel}}
    \State Server sends $\theta_{1:k_c}$, where $p_{k_c}=p_{\max}^c$
      \Comment{largest subnetwork of client $c$}
    \For{$e=1,\ldots,E$}
      \State Sample $k\sim\operatorname{Uniform}\{1,\ldots,k_c\}$
        and a minibatch $\mathcal B$ from $\mathcal D_c$
      \State $\displaystyle
        \theta_{1:k}^c\gets\theta_{1:k}^c
        -\eta\nabla_{\theta_{1:k}}
        \widehat L_k(\theta^c;\mathcal B)$
    \EndFor
    \State Client sends $\theta_{1:k_c}^c$
  \EndFor
  \ForAll{$j=1,\ldots,K$ with $\{c\in\SC_t:k_c\geq j\}\neq\emptyset$}
    \State $\displaystyle
      \theta_j\gets
      \frac{\sum_{c\in\SC_t:\,k_c\geq j}n_c\,\theta_j^c}
           {\sum_{c\in\SC_t:\,k_c\geq j}n_c}$
  \EndFor
\EndFor
\State \Return $\theta$
\end{algorithmic}
\end{algorithm}

\paragraph{Server aggregation in Frozen FjORD.}
  Let \( \Delta\theta^c \) be the parameter update computed by client \( c \), let \( n_c \) be the number of local examples this client has, and let \( m_{i_c} \) be the mask of trainable parameters associated with its width.
  For each parameter coordinate  \( j \), the server update is
  \begin{equation*}
    \theta^{t+1}_j
    =
    \theta^t_j
    +
    \frac{
        \sum_{c \in \SC_t}
        n_c m_{i_c,j} \Delta\theta^c_j
    }{
        \sum_{c \in \SC_t}
        n_c m_{i_c,j}
    }
    \qquad
    \text{if }
    \sum_{c \in \SC_t}
    n_c m_{i_c,j} > 0,
  \end{equation*}
  where \( \SC_t \) is the set of active clients at round \( t \).
  If no selected client trains coordinate \( j \), then \( \theta^{t+1}_j = \theta^t_j \).

\section{Convergence analysis}
\label{app:theory}
% Common problem setting for Ordered Dropout and Frozen FjORD in the linear
% SVD model.

\subsection{Problem setting and notation}
\label{sec:common_problem_setting}

% \paragraph{Linear setting.}
  We consider the problem learned with Ordered Dropout. As a model, we use a neural network parametrized by \( F(x;\theta) \) with \( \theta = (\theta_1, \theta_2, \dots, \theta_K) \), and train it. Here the width-\( k \) sub-network \( F_k \) keeps only first \( k \) sub models, in particular $\theta_1, \theta_2, \dots, \theta_k$.

\begin{definition}[Nested parameter blocks]
\label{def:nested_parameter_blocks}

For each width \(k\in\{1,\ldots,K\}\), let \(M_k\) be the binary mask that
selects the parameter blocks
\[
\theta_1,\theta_2,\ldots,\theta_k.
\]
The masks are nested: for every \(k=2,\ldots,K\), every parameter selected by
\(M_{k-1}\) is also selected by \(M_k\). Equivalently,
\[
M_{k-1}\le M_k
\]
elementwise.

Define the incremental masks by
\[
\Delta M_1=M_1,
\]
and for \(k=2,\ldots,K\),
\[
\Delta M_k=M_k-M_{k-1}.
\]
Since the masks are nested, each \(\Delta M_k\) is again a binary mask. It
selects exactly the newly introduced parameter block \(\theta_k\), while all
previously selected blocks remain frozen.
\end{definition}

\begin{definition}[Width-$k$ loss and Ordered Dropout objective]
\label{def:width_loss_and_od_objective}
Let the optimization loss be $\ell(\hat{y}, y)$ and let
$$\ell_k(x; \theta) =  \ell((F_k(x; \theta), y)$$

Its the $k-th$ expected loss is:
\begin{equation*}
    \mathcal L_k(\theta)
    =
    \mathbb E_{(x,y)\sim (X,Y)} \ell_k(x; \theta).
\end{equation*}
The Ordered Dropout objective is
\begin{equation}
    \mathcal L(\theta)
    =
    \mathbb E_k\mathcal L_k(\theta)
    =
    \frac1K\sum_{k=1}^{K}\mathcal L_k(\theta).
    \label{eq:setting-od-objective}
\end{equation}
\end{definition}

\paragraph{Ordered Dropout and Frozen OD updates.}
At step $t$, sample
\begin{equation*}
    k_t\sim\operatorname{Uniform}\{1,\ldots,K\},
    \qquad
    x_t\sim X.
\end{equation*}
Plain Ordered Dropout uses
\begin{equation*}
    \theta^{t+1}
    =
    \theta^t
    -\eta_t
    \nabla_\theta \ell_{k_t}(x_t;\theta^t).
\end{equation*}
The gradient is supported on the active mask $M_{k_t}$.  Frozen OD uses
the same sampled subnetwork, forward map, and loss, but restricts the
backward update to the incremental mask:
\begin{equation*}
    \theta^{t+1}
    =
    \theta^t
    -\eta_t
    \Delta M_{k_t}\odot
    \nabla_\theta\ell_{k_t}(x_t;\theta^t).
\end{equation*}
Thus inherited parameters participate in the forward pass but remain
frozen.  Ordered Dropout and Frozen OD differ only in the backward mask;
their subnetworks and objective are the same.

% \input{sections/theory/same_optimum}
% !TEX root = ../../main.tex

\subsection{Optimization complexity}
\label{sec:optimization_complexity}

\subsubsection{Ordered Dropout}
\label{sec:ordered_dropout_complexity}

For brevity, write
\begin{equation*}
    g_i(\theta) = \nabla\mathcal L_i(\theta),
    \qquad
    g(\theta) = \nabla\mathcal L(\theta).
\end{equation*}

For every $i=1,\ldots,K$, let $L_i>0$ be a Lipschitz constant of $g_i$ on a common convex parameter region containing all iterates and update segments:
\begin{equation}
    \lVert g_i(\theta)-g_i(\theta')\rVert_2
    \leq
    L_i\lVert\theta-\theta'\rVert_2.
    \label{eq:od-width-smoothness}
\end{equation}
Let
\begin{equation}
    \overline L
    =
    \frac1K\sum_{i=1}^{K}L_i,
    \qquad
    L_{\max}
    =
    \max_{1\leq i\leq K}L_i.
    \label{eq:od-smoothness-constants}
\end{equation}
\begin{lemma}[Smoothness of the Ordered Dropout objective]
\label{lemma:od-objective-smoothness}
Under~\eqref{eq:od-width-smoothness}, $\overline L$ is a Lipschitz constant of $g$. Moreover, $\overline L\leq~L_{\max}$.
\end{lemma}

\begin{proof}
By the definition of $\mathcal L$ (see~\eqref{eq:setting-od-objective}) and~\eqref{eq:od-width-smoothness},
\begin{equation}
    \lVert g(\theta)-g(\theta')\rVert_2
    \leq
    \frac1K\sum_{i=1}^{K}
    \lVert g_i(\theta)-g_i(\theta')\rVert_2
    \leq
    \overline L\lVert\theta-\theta'\rVert_2.
    \label{eq:od-objective-smoothness}
\end{equation}
The second claim follows directly from~\eqref{eq:od-smoothness-constants}.
\end{proof}

For this analysis, Ordered Dropout samples $k_t$ independently and uniformly from $\{1,\ldots,K\}$ and uses the exact gradient of the selected width loss:
\begin{equation}
    \theta^{t+1}
    =
    \theta^t-\eta g_{k_t}(\theta^t).
    \label{eq:od-width-gradient-update}
\end{equation}
The same learning rate is used for every width and every parameter. Uniform sampling gives
\begin{equation}
    \mathbb E[g_{k_t}(\theta^t)\mid\theta^t]
    =
    g(\theta^t).
    \label{eq:od-width-gradient-unbiasedness}
\end{equation}
Finally, let
\begin{equation}
    \mathcal L^{\inf}
    =
    \inf_\theta\mathcal L(\theta),
    \qquad
    \Delta_{\mathrm{OD}}
    =
    \mathcal L(\theta^0)-\mathcal L^{\inf}.
    \label{eq:od-objective-gap}
\end{equation}
Let the width-gradient disagreement be
\begin{equation}
    D(\theta)
    =
    \frac1K\sum_{i=1}^{K}
    \lVert
        g_i(\theta)
        -g(\theta)
    \rVert_2^2.
    \label{eq:od-gradient-disagreement}
\end{equation}
We consider the following three alternative assumptions.

\begin{assumption}[Expected smoothness]
\label{ass:od-expected-smoothness-app}
Following Assumption~2 of paper~\cite{khaled2022better}, suppose there are constants $A_{\mathrm{ES}}, B_{\mathrm{ES}}, C_{\mathrm{ES}}\geq0$ such that
\begin{equation*}
    \mathbb E[\lVert g_{k_t}(\theta)\rVert_2^2]
    \leq
    2A_{\mathrm{ES}}\bigl(
        \mathcal L(\theta)
        -\mathcal L^{\inf}
    \bigr)
    +
    B_{\mathrm{ES}}\lVert g(\theta)\rVert_2^2
    +C_{\mathrm{ES}}
\end{equation*}
for every $\theta$ in the parameter region.
\end{assumption}

% \begin{assumption}[Relative disagreement]
% \label{ass:od-relative-disagreement-app}
% There is a constant $\rho\geq0$ such that
% \begin{equation*}
%     D(\theta_t)
%     \leq
%     \rho
%     \lVert g(\theta_t)\rVert_2^2
% \end{equation*}
% almost surely for every iteration $t$.
% \end{assumption}

% \begin{assumption}[Bounded disagreement]
% \label{ass:od-bounded-disagreement-app}
% There is a constant $\varrho\geq0$ such that
% \begin{equation*}
%     D(\theta_t) \leq \varrho
% \end{equation*}
% almost surely for every iteration $t$.
% \end{assumption}

\begin{lemma}[Second moment of the width gradient]
\label{lemma:od-gradient-second-moment}
Under uniform width sampling,
\begin{equation}
\begin{aligned}
    \mathbb E[
        \lVert g_{k_t}(\theta^t)\rVert_2^2
        \mid\theta^t
    ]=
    \lVert g(\theta^t)\rVert_2^2+D(\theta^t)
\end{aligned}
    \label{eq:od-gradient-second-moment}
\end{equation}
for every iteration $t$.
\end{lemma}

\begin{proof}
Expanding~\eqref{eq:od-gradient-disagreement} and using the definition of $g$ gives
\begin{equation}
\begin{aligned}
    D(\theta^t)
    =
    \frac1K\sum_{i=1}^{K}
    \lVert g_i(\theta^t)\rVert_2^2-
    \lVert g(\theta^t)\rVert_2^2,
\end{aligned}
    \label{eq:od-gradient-disagreement-expansion}
\end{equation}
The first term is the conditional expectation in~\eqref{eq:od-gradient-second-moment} because $k_t$ is uniform on $\{1,\ldots,K\}$. Rearranging~\eqref{eq:od-gradient-disagreement-expansion} proves the claim.
\end{proof}

Let the width losses have finite infima
\begin{equation*}
    \mathcal L_i^{\inf}
    =
    \inf_\theta\mathcal L_i(\theta).
\end{equation*}
Define the residual gap
\begin{equation}
    \Delta_{\inf}^{\mathrm{OD}}
    =\mathcal L^{\inf}-\frac1K\sum_{i=1}^{K}\mathcal L_i^{\inf}
    \geq0.
    \label{eq:od-residual-gap}
\end{equation}

\begin{lemma}[Vanishing expected-smoothness residual]
\label{lem:od-zero-residual}
Suppose there is a parameter vector $\theta^\star$ such that $\mathcal L_i(\theta^\star)=\mathcal L_i^{\inf}$ for every $i=1,\ldots,K$.
Then
\begin{equation}
    \mathcal L^{\inf}
    =
    \frac1K\sum_{i=1}^{K}\mathcal L_i^{\inf},
    \label{eq:od-infimum-interchange}
\end{equation}
and $\Delta_{\inf}^{\mathrm{OD}}=0$.
\end{lemma}

\begin{proof}

For every $\theta$,
\begin{equation*}
    \mathcal L(\theta)
    =
    \frac1K\sum_{i=1}^{K}\mathcal L_i(\theta)
    \geq
    \frac1K\sum_{i=1}^{K}\mathcal L_i^{\inf}
    =
    \mathcal L(\theta^\star).
\end{equation*}
Taking the infimum over $\theta$ proves~\eqref{eq:od-infimum-interchange}. Substitution in~\eqref{eq:od-residual-gap} gives $\Delta_{\inf}^{\mathrm{OD}}=0$.
\end{proof}

In each result below, the learning rate is chosen as specified in the proof.

\begin{proposition}[Complexity under expected smoothness]
\label{prop:od-expected-smoothness-app}
Suppose each width loss $\mathcal L_i$ is globally $L_i$-smooth and bounded below. For every $\varepsilon>0$, let
\begin{equation*}
\boxed{
    T_{\mathrm{ES}}(\varepsilon)=\max\left\{1,\left\lceil
        \frac{144\Delta_{\mathrm{OD}}^2\overline L L_{\max}}{\varepsilon^4}
    \right\rceil,
    \left\lceil
        \frac{48\Delta_{\mathrm{OD}}\Delta_{\inf}^{\mathrm{OD}}\overline L L_{\max}}{\varepsilon^4}
    \right\rceil\right\}.
    }
\end{equation*}
Then Ordered Dropout guarantees
\begin{equation}
    \min_{0\leq t<T_{\mathrm{ES}}(\varepsilon)}
    \mathbb E
    \lVert g(\theta^t)\rVert_2^2
    \leq
    \varepsilon^2.
    \label{eq:od-expected-smoothness-stationarity}
\end{equation}
\end{proposition}

\begin{proof}
Under uniform sampling, one independent width draw corresponds to $\tau=1$ and $q_i=1/K$. Proposition~3(i) of paper~\cite{khaled2022better} then gives
\begin{equation}
    A_{\mathrm{ES}}
    =
    \max_i\frac{L_i}{\tau Kq_i}
    =
    L_{\max},
    \qquad
    B_{\mathrm{ES}}
    =
    1-\frac1\tau
    =
    0,
    \qquad
    C_{\mathrm{ES}}
    =
    2A_{\mathrm{ES}}\Delta_{\inf}^{\mathrm{OD}}
    =2L_{\max}\Delta_{\inf}^{\mathrm{OD}}.
    \label{eq:od-expected-smoothness-paper-constants}
\end{equation}
Thus Assumption~\ref{ass:od-expected-smoothness} holds with a possibly positive residual. For $T=T_{\mathrm{ES}}(\varepsilon)$, choose
\begin{equation*}
    \eta
    =
    \min\left\{
        \frac1{\sqrt{\overline L L_{\max}T}},
        \frac{\varepsilon^2}{4\overline L L_{\max}\Delta_{\inf}^{\mathrm{OD}}}
    \right\}.
\end{equation*}
The second term is taken as $+\infty$ when $\Delta_{\inf}^{\mathrm{OD}}=0$. Theorem~2 of~\citet{khaled2022better}, with objective smoothness constant $\overline L$, gives
\begin{equation*}
    \min_{0\leq t<T}\mathbb E\lVert g(\theta^t)\rVert_2^2
    \leq\frac{2(1+\overline L L_{\max}\eta^2)^T\Delta_{\mathrm{OD}}}{\eta T}
        +\overline L C_{\mathrm{ES}}\eta
    \leq\frac{6\Delta_{\mathrm{OD}}}{\eta T}+\overline L C_{\mathrm{ES}}\eta
    \leq\varepsilon^2.
\end{equation*}
Here $(1+\overline L L_{\max}\eta^2)^T\leq e<3$. The choices of $T$ and $\eta$ make each of the last two terms at most $\varepsilon^2/2$.
\end{proof}

If the width losses have a common minimizer, Lemma~\ref{lem:od-zero-residual} gives $\Delta_{\inf}^{\mathrm{OD}}=0$. The bound then reduces to
\begin{equation*}
    T_{\mathrm{ES}}(\varepsilon)=\max\left\{1,
        \left\lceil\frac{144\Delta_{\mathrm{OD}}^2\overline L L_{\max}}{\varepsilon^4}\right\rceil\right\},
    \qquad
    \eta=\frac1{\sqrt{\overline L L_{\max}T_{\mathrm{ES}}(\varepsilon)}}.
\end{equation*}

\begin{proposition}[Complexity under bounded disagreement]
\label{prop:od-bounded-disagreement}
Suppose Assumption~\ref{ass:od-bounded-disagreement} holds. For every $\varepsilon>0$, let
\begin{equation*}
\boxed{
    T_{\mathrm{bd}}(\varepsilon)
    =
    \max\left\{
        1,
        \left\lceil
            \frac{4\Delta_{\mathrm{OD}}}{\varepsilon^2}
            \max\left\{
                L_{\max},
                \frac{2\overline L \varrho}{\varepsilon^2}
            \right\}
        \right\rceil
    \right\}.
}
\end{equation*}

Then Ordered Dropout guarantees
\begin{equation}
    \min_{0\leq t<T_{\mathrm{bd}}(\varepsilon)}
    \mathbb E
    \lVert g(\theta^t)\rVert_2^2
    \leq
    \varepsilon^2.
    \label{eq:od-bounded-disagreement-stationarity}
\end{equation}
\end{proposition}

\begin{proof}
Let
\begin{equation*}
    H_\varepsilon
    =
    \max\left\{
        L_{\max},
        \frac{2\overline L \varrho}{\varepsilon^2}
    \right\},
    \qquad
    \eta_\varepsilon
    =
    \frac1{H_\varepsilon},
    \qquad
    \eta = \eta_\varepsilon.
\end{equation*}
Applying~\eqref{eq:od-objective-smoothness} to the update~\eqref{eq:od-width-gradient-update}, taking the conditional expectation, and using~\eqref{eq:od-width-gradient-unbiasedness} and Lemma~\ref{lemma:od-gradient-second-moment} gives
\begin{equation*}
    \mathbb E[
        \mathcal L(\theta^{t+1})
        \mid\theta^t
    ]
    \leq
    \mathcal L(\theta^t)
    -\eta
    \left(
        1-\frac{\overline L\eta}{2}
    \right)
    \lVert g(\theta^t)\rVert_2^2+
    \frac{\overline L\eta^2}{2}D(\theta^t).
\end{equation*}
Since $\eta\leq1/L_{\max}$ and $\overline L\leq L_{\max}$, Assumption~\ref{ass:od-bounded-disagreement} gives
\begin{equation*}
    \mathbb E[
        \mathcal L(\theta^{t+1})
        \mid\theta^t
    ]
    \leq
    \mathcal L(\theta^t)
    -\frac{\eta}{2}
    \lVert g(\theta^t)\rVert_2^2+
    \frac{\overline L\eta^2\varrho}{2}.
\end{equation*}
Taking total expectations and summing from $t=0$ to $T-1$ yields
\begin{equation*}
    \frac{\eta}{2}
    \sum_{t=0}^{T-1}
    \mathbb E
    \lVert g(\theta^t)\rVert_2^2
    \leq
    \Delta_{\mathrm{OD}}
    +\frac{T\overline L\eta^2\varrho}{2}.
\end{equation*}
Dividing by $\eta T/2$ gives
\begin{equation*}
    \min_{0\leq t<T}
    \mathbb E
    \lVert g(\theta^t)\rVert_2^2
    \leq
    \frac{2\Delta_{\mathrm{OD}}}{\eta T}
    +\overline L\eta \varrho.
\end{equation*}
The choice $\eta=\eta_\varepsilon$ satisfies
\begin{equation*}
    \overline L\eta_\varepsilon \varrho
    \leq
    \frac{\varepsilon^2}{2}.
\end{equation*}
The definition of $T_{\mathrm{bd}}(\varepsilon)$ also gives
\begin{equation*}
    \frac{2\Delta_{\mathrm{OD}}}
         {\eta_\varepsilon T_{\mathrm{bd}}(\varepsilon)}
    \leq
    \frac{\varepsilon^2}{2}.
\end{equation*}
Together these inequalities prove~\eqref{eq:od-bounded-disagreement-stationarity}.
\end{proof}

\subsubsection{Staged Frozen OD}
\label{sec:staged_frozen_complexity}

At stage $k$, the prefix $F_{k-1}$ is frozen and only the newly activated
parameter block is optimized.  Let $\theta^{k,t}$ denote the full parameter
vector after $t$ updates within stage $k$; $\theta^{k,0}$ is the stage
initialization.  Let
\begin{equation}
    g_k^{\mathrm{fr}}(\theta)=\Delta M_k\odot g_k(\theta)
    \label{eq:frozen-stage-gradient}
\end{equation}
be the width-$k$ gradient restricted to this block.  We use the exact
expected gradient and the update
\begin{equation}
    \theta^{k,t+1}
    =
    \theta^{k,t}-\frac1{L_k}g_k^{\mathrm{fr}}(\theta^{k,t}),
    \label{eq:frozen-stage-update}
\end{equation}
where $L_k$ is the width-$k$ constant in
\eqref{eq:od-width-smoothness}.  Let
\begin{equation}
    \Delta_k=\mathcal L_k(\theta^{k,0})-\mathcal L_k^{\inf}
    \label{eq:frozen-stage-gap}
\end{equation}
be the initial width-loss gap, and let
\begin{equation}
    w_k=\frac{K-k+1}{K}.
    \label{eq:frozen-stage-weight}
\end{equation}
After $T_k$ updates, let $\theta^k$ be an iterate with the smallest
restricted-gradient norm among
$\theta^{k,0},\ldots,\theta^{k,T_k-1}$.  This iterate is frozen and used
in the next stage; $\theta^K$ denotes the final model.

Later stages can change the contribution of a frozen block to the full
Ordered Dropout gradient.  We quantify this stage-to-final mismatch
directly.

% \begin{assumption}[Bounded stage-to-final gradient mismatch]
% \label{ass:frozen-gradient-mismatch-app}
%   There is a constant $\delta\geq0$, independent of the stage budgets, such
%     that every sequence of selected stage iterates satisfies
%     \begin{equation}
%       \sum_{k=1}^{K}
%       \left\lVert
%           \Delta M_k\odot g(\theta_K)
%           -
%           w_k g_k^{fr}(\theta_k)
%       \right\rVert_2^2
%       \leq
%       \delta^2,
%       \label{eq:frozen-gradient-mismatch}
%     \end{equation}
%     respectively by this iteration.
%   \end{assumption}

\begin{lemma}[Frozen-gradient bound]
\label{lem:frozen-gradient-decomposition}
Under Assumption~\ref{ass:frozen-gradient-mismatch}, the final model
satisfies
\begin{equation}
    \left\lVert g(\theta^K)\right\rVert_2
    \leq
    \delta
    +
    \left(
        \sum_{k=1}^{K}
        w_k^2
        \left\lVert
            g_k^{\mathrm{fr}}(\theta^k)
        \right\rVert_2^2
    \right)^{1/2}.
    \label{eq:frozen-gradient-decomposition}
\end{equation}
\end{lemma}

\begin{proof}
The incremental masks are disjoint and cover all parameter coordinates.
Consequently,
\begin{equation*}
\begin{aligned}
    \left\lVert g(\theta^K)\right\rVert_2
    &\leq
    \left\lVert
        \sum_{k=1}^{K}
        w_k g_k^{\mathrm{fr}}(\theta^k)
    \right\rVert_2
    +
    \left\lVert
        \sum_{k=1}^{K}
        \left(
            \Delta M_k\odot g(\theta^K)
            -
            w_k g_k^{\mathrm{fr}}(\theta^k)
        \right)
    \right\rVert_2\\
    &=
    \left(
        \sum_{k=1}^{K}
        w_k^2
        \left\lVert
            g_k^{\mathrm{fr}}(\theta^k)
        \right\rVert_2^2
    \right)^{1/2}
    +
    \left(
        \sum_{k=1}^{K}
        \left\lVert
            \Delta M_k\odot g(\theta^K)
            -
            w_k g_k^{\mathrm{fr}}(\theta^k)
        \right\rVert_2^2
    \right)^{1/2}.
\end{aligned}
\end{equation*}
Since $\mathcal L_k$ depends only on the blocks $1,\ldots,k$, which stay
frozen after stage $k$, we have
$g_k^{\mathrm{fr}}(\theta^k)=\Delta M_k\odot g_k(\theta^K)$.  The last term
is therefore the left-hand side of~\eqref{eq:frozen-gradient-mismatch}, and
Assumption~\ref{ass:frozen-gradient-mismatch} proves the claim.
\end{proof}

\begin{proposition}[Complexity of Staged Frozen OD]
\label{prop:frozen-main-gradient-complexity}
Suppose~\eqref{eq:od-width-smoothness} and
Assumption~\ref{ass:frozen-gradient-mismatch} hold. Consider the exact-gradient stage updates \eqref{eq:frozen-stage-update}, with each stage selecting an iterate of minimum restricted-gradient norm as defined above.  Then
\begin{equation}
    \left\lVert g(\theta^K)\right\rVert_2
    \leq
    \delta
    +
    \left(
        \sum_{k=1}^{K}
        \frac{2w_k^2L_k\Delta_k}{T_k}
    \right)^{1/2}.
    \label{eq:frozen-main-gradient-rate}
\end{equation}
Let
\begin{equation}
    C_{\mathrm{fr}}=\sum_{k=1}^{K}w_k\sqrt{L_k\Delta_k}.
    \label{eq:frozen-complexity-constant}
\end{equation}
For every $\varepsilon>\delta$, choose
\begin{equation}
    T_k(\varepsilon,\delta)
    =
    \max\left\{
        1,
        \left\lceil
            \frac{2C_{\mathrm{fr}}}{(\varepsilon-\delta)^2}
            w_k\sqrt{L_k\Delta_k}
        \right\rceil
    \right\}.
    \label{eq:frozen-stage-budget}
\end{equation}
Then
\begin{equation}
\boxed{
    \left\lVert g(\theta^K)\right\rVert_2
    \leq
    \varepsilon,
    \qquad
    T_{\mathrm{fr}}(\varepsilon,\delta)
    =
    \sum_{k=1}^{K}T_k(\varepsilon,\delta)
    \leq
    K+
    \frac{2C_{\mathrm{fr}}^2}{(\varepsilon-\delta)^2}.
}
    \label{eq:frozen-main-gradient-complexity}
\end{equation}
\end{proposition}

\begin{proof}
Since $\Delta M_k$ is an orthogonal coordinate projection, the descent
lemma and~\eqref{eq:frozen-stage-update} give
\begin{equation*}
    \mathcal L_k(\theta^{k,t+1})
    \leq
    \mathcal L_k(\theta^{k,t})
    -
    \frac1{2L_k}
    \left\lVert
        g_k^{\mathrm{fr}}(\theta^{k,t})
    \right\rVert_2^2.
\end{equation*}
Summing over $t=0,\ldots,T_k-1$ gives
\begin{equation}
    \left\lVert
        g_k^{\mathrm{fr}}(\theta^k)
    \right\rVert_2^2
    \leq
    \frac{2L_k\Delta_k}{T_k}.
    \label{eq:frozen-one-stage-rate}
\end{equation}
Lemma~\ref{lem:frozen-gradient-decomposition} and
\eqref{eq:frozen-one-stage-rate} give
\begin{equation*}
    \left\lVert g(\theta^K)\right\rVert_2
    \leq
    \delta
    +
    \left(
        \sum_{k=1}^{K}
        \frac{2w_k^2L_k\Delta_k}{T_k}
    \right)^{1/2},
\end{equation*}
which proves~\eqref{eq:frozen-main-gradient-rate}.

If $C_{\mathrm{fr}}=0$, then $T_k(\varepsilon,\delta)=1$ for every $k$
and every term in~\eqref{eq:frozen-main-gradient-rate} is zero.  Both
claims follow because $\delta<\varepsilon$.  Suppose now that
$C_{\mathrm{fr}}>0$.
The choice~\eqref{eq:frozen-stage-budget} gives
\begin{equation*}
    \frac{2w_k^2L_k\Delta_k}{T_k(\varepsilon,\delta)}
    \leq
    \frac{(\varepsilon-\delta)^2}{C_{\mathrm{fr}}}
    w_k\sqrt{L_k\Delta_k}.
\end{equation*}
Summing over $k$ and using~\eqref{eq:frozen-main-gradient-rate} proves
$\lVert g(\theta^K)\rVert_2\leq\delta+(\varepsilon-\delta)=\varepsilon$.
Finally, $\max\{1,\lceil a\rceil\}\leq a+1$ for $a\geq0$ gives
\begin{equation*}
    T_{\mathrm{fr}}(\varepsilon,\delta)
    \leq
    K+
    \frac{2C_{\mathrm{fr}}^2}{(\varepsilon-\delta)^2}.
\end{equation*}
\end{proof}

Thus, for every $\varepsilon>\delta$, the sufficient effective-update
complexity is
\begin{equation*}
    T_{\mathrm{fr}}
    =
    O\!\left(
        \frac{C_{\mathrm{fr}}^2}
             {(\varepsilon-\delta)^2}
    \right).
\end{equation*}
The constant $\delta$ is a stationarity floor; the assumption alone gives
no guarantee for $\varepsilon\leq\delta$.

% Intentionally empty (kept non-empty so arXiv does not drop it).

\section{Additional results on Frozen OD properties}
\label{sec:appendix_additional_properties}

We start with the communication overhead, then discuss the optimizer-state memory, and finally present our main results on optimization complexity.

Let us introduce notation, that will be useful for the following. 
Consider two consecutive widths \( p_k \) and \( p_{k+1} \), with \( p_k < p_{k+1} \).
We denote by \( W = C_l C_{l+1} \) the number of parameters in the corresponding weight tensor.
The amount of active parameters in the \( (k+1) \)-th submodel is
\begin{equation*}
    N_{k+1}
    =
    (p_{k+1} C_l) (p_{k+1} C_{l+1}) = p^2_{k+1} W.
\end{equation*}
\subsection{Communication overhead}
We show that the freezing mechanism in Frozen OD reduces communication in federated training.
In standard FjORD, each client that trains the active \( (k+1) \)-th submodel needs to share updates for the full active parameter prefix, whose size is proportional to \( N_{k+1} \).
In contrast, Frozen FjORD only updates the newly introduced parameter ring between widths \( p_k \) and \( p_{k+1} \).
Since the parameters belonging to the smaller prefix are frozen, they need not be transmitted.
Therefore, the communicated update size is reduced to
\begin{equation*}
\Delta N_{k+1}
=
\left(p_{k+1}^2 - p_k^2\right)W.
\end{equation*}
Hence, the relative communication cost of Frozen FjORD compared with standard FjORD is
\begin{equation*}
\frac{\Delta N_{k+1}}{N_{k+1}}
=
1 -
\left(\frac{p_k}{p_{k+1}}\right)^2.
\end{equation*}
Thus, in a federated setting, Frozen FjORD reduces communication by requiring clients to share only the trainable ring parameters rather than the whole active subnetwork.
\subsection{Optimizer-state memory}
FjORD trains the entire active prefix. Therefore, with an Adam-like optimizer, which stores the parameter, its gradient, and two moment estimates, the memory used is
\begin{equation*}
    M_{\mathrm{FjORD}}^{(k+1)}
    =
    4b N_{k+1}
    =
    4b p_{k+1}^2 W,
\end{equation*}
where \( b \) is the number of bytes per stored entry.
Frozen FjORD stores the full active weight tensor for the forward pass, but gradients and optimizer states are required only for the newly introduced parameter ring:
\begin{equation*}
    \Delta N_{k+1}
    =
    N_{k+1} - N_k
    =
    \left(p_{k+1}^2 - p_k^2\right) W.
\end{equation*}
Thus, the memory used is
\begin{equation*}
    M_{\mathrm{Frozen}}^{(k+1)}
    =
    b
    \left(
        N_{k+1}
        +
        3\Delta N_{k+1}
    \right)
    =
    b
    \left[
        p_{k+1}^2
        +
        3\left(p_{k+1}^2-p_k^2\right)
    \right] W.
\end{equation*}
Equivalently, comparing only the additional memory beyond the weights needed for the forward pass, standard FjORD requires
\begin{equation*}
    M_{\mathrm{extra,FjORD}}^{(k+1)}
    =
    3b p_{k+1}^2 W,
\end{equation*}
whereas Frozen FjORD requires
\begin{equation*}
    M_{\mathrm{extra,Frozen}}^{(k+1)}
    =
    3b
    \left(p_{k+1}^2-p_k^2\right) W.
\end{equation*}
The ratio of additional optimizer-state memory is therefore
\begin{equation*}
    \frac{
        M_{\mathrm{extra,Frozen}}^{(k+1)}
    }{
        M_{\mathrm{extra,FjORD}}^{(k+1)}
    }
    =
    1 -
    \left(
        \frac{p_k}{p_{k+1}}
    \right)^2.
\end{equation*}
For uniformly spaced widths \( p_k=k\delta \) and \( p_{k+1}=(k+1)\delta \), this becomes
\begin{equation*}
    \frac{
        M_{\mathrm{extra,Frozen}}^{(k+1)}
    }{
        M_{\mathrm{extra,FjORD}}^{(k+1)}
    }
    =
    \frac{(k+1)^2-k^2}{(k+1)^2}
    =
    \frac{2k+1}{(k+1)^2}.
\end{equation*}
Thus, Frozen FjORD changes the dominant optimizer-state cost from scaling with the full active subnetwork to scaling only with the newly added parameter ring between consecutive ordered subnetworks, while leaving the model architecture and forward computation unchanged.

\section{Experiments}
\label{app:experiments}
\subsection{Synthetic Experiment}
\label{app:synthetic}
\subsubsection{Setup}
\label{app:sythetic_experiment_setup}
We consider a noise-free linear problem in dimension $d=5$. We independently sample $n=6000$ latent points from the uniform distribution over the unit ball, $z_i\sim\operatorname{Unif}(\{z\in\mathbb{R}^d:\|z\|_2\leq1\})$. 

We define $D=\operatorname{diag}(15,4,2,1,0)$, sample a random rotation matrix $Q$, and set $A=QDQ^\top$. The observed data are $x_i=Az_i$, and the dataset is $X=\{x_i\}_{i=1}^n$. We keep the sampled dataset fixed throughout training.

We use a two-layer linear autoencoder without biases or nonlinear activation functions. Let $u_j^\top$ denote the weights from the input to hidden unit $j$, and let $v_j$ denote the weights from hidden unit $j$ to the output. The width-$k$ model is $$F_k(x;\theta)=\sum_{j=1}^k v_j u_j^T x,$$ where the parameters are $\theta=\{u_j,v_j\}_{j=1}^d$.

Its reconstruction loss is $$L_k(\theta)=\frac{1}{nd}\sum_{i=1}^n\|x_i-F_k(x_i;\theta)\|_2^2,$$ and the objective averaged over all widths is $$L(\theta)=\frac{1}{d}\sum_{k=1}^dL_k(\theta)$$.  We also define $L_k^\star$ as the minimum reconstruction loss of a rank-$k$ linear model, computed using the rank-$k$ truncated SVD of the data matrix, and report the gap $GAP_k(\theta)=L_k(\theta)-L_k^\star$. 

We train for $10\_000$ steps using zero-momentum SGD. Every update uses the full fixed dataset, so the only source of stochasticity is the choice of model width. We clip the norm of the active gradient to one. 

We compare three training rules. 

For \textbf{Ordered Dropout}, we sample $k$ uniformly from $\{1,\ldots,d\}$ at each step, compute $L_k$, and update all hidden units $j\leq k$. 

For \textbf{Frozen Ordered Dropout}, the width is sampled in the same way and the forward pass is the same, but only the newly selected unit $(u_k,v_k)$ is updated; the parameters of units $j<k$ are kept frozen.

For \textbf{Staged Frozen Ordered Dropout}, we start with width $k=1$ and update only $(u_k,v_k)$. We increase the active width from $k$ to $k+1$ when the change of $L_k$ between two consecutive optimization steps is at most $10^{-10}$ for $10$ consecutive optimization steps. Previously learned units remain part of the forward pass after a switch but are not updated.

\subsubsection{Learning Rate Tuning}
\label{app:synthetic_lr_tuning}
\begin{figure}[t]
    \centering
    \includegraphics[width=0.6\linewidth]{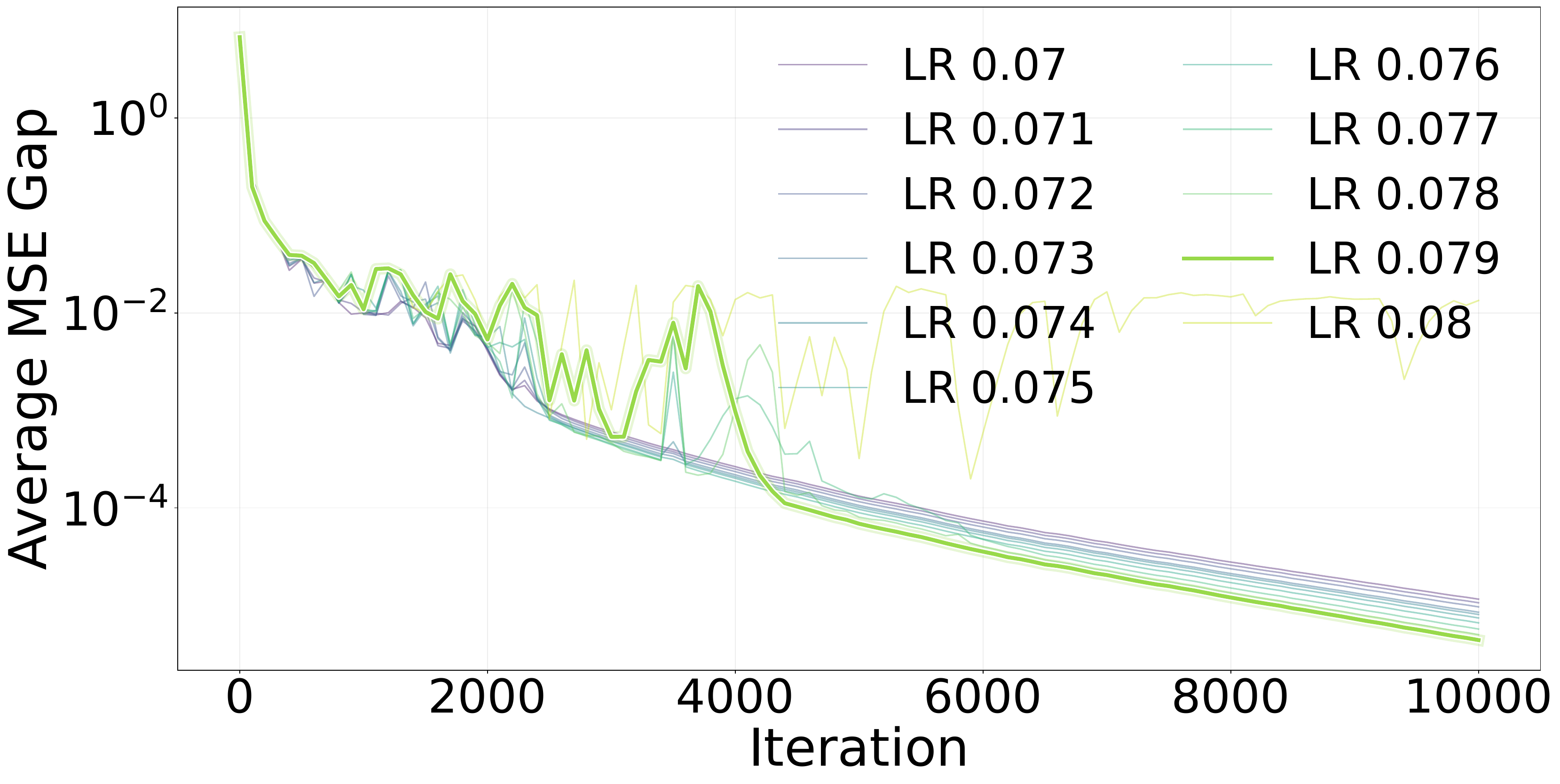}
    \caption{We illustrate the average over the widths GAP between optimal SVD reconstruction loss and the learned one. We do learning rate tunning for the synthetic SVD experiment. The bold line is the evolution dynamics for learning rate $0.079$.}
    \label{fig:lr_tunning_for_sythetic}
  \end{figure}

We do learning rate tuning for Ordered Dropout. We run the learning rate tuning with the grid and find the optimal value in figure~\ref{fig:lr_tunning_for_sythetic}, where the best learning rate for Ordered Dropout training is $0.079$.

For Frozen OD, we use one fixed learning rate per width, \( (\eta_1, \dots, \eta_5) = (0.0357, 0.0540, 0.0559, 0.1294, 0.1003) \), found by a coordinate search over one width at a time.
Staged Frozen OD sets \( \eta_k = c / \lambda_{\max}(H_k) \) at the beginning of each stage, where \( H_k \) is the Hessian of \( L_k \) with respect to the parameters that the stage updates; we use \( c = 1.85 \), selected on held-out seeds.

  \begin{figure}[t]
    \centering
    \includegraphics[width=0.6\linewidth]{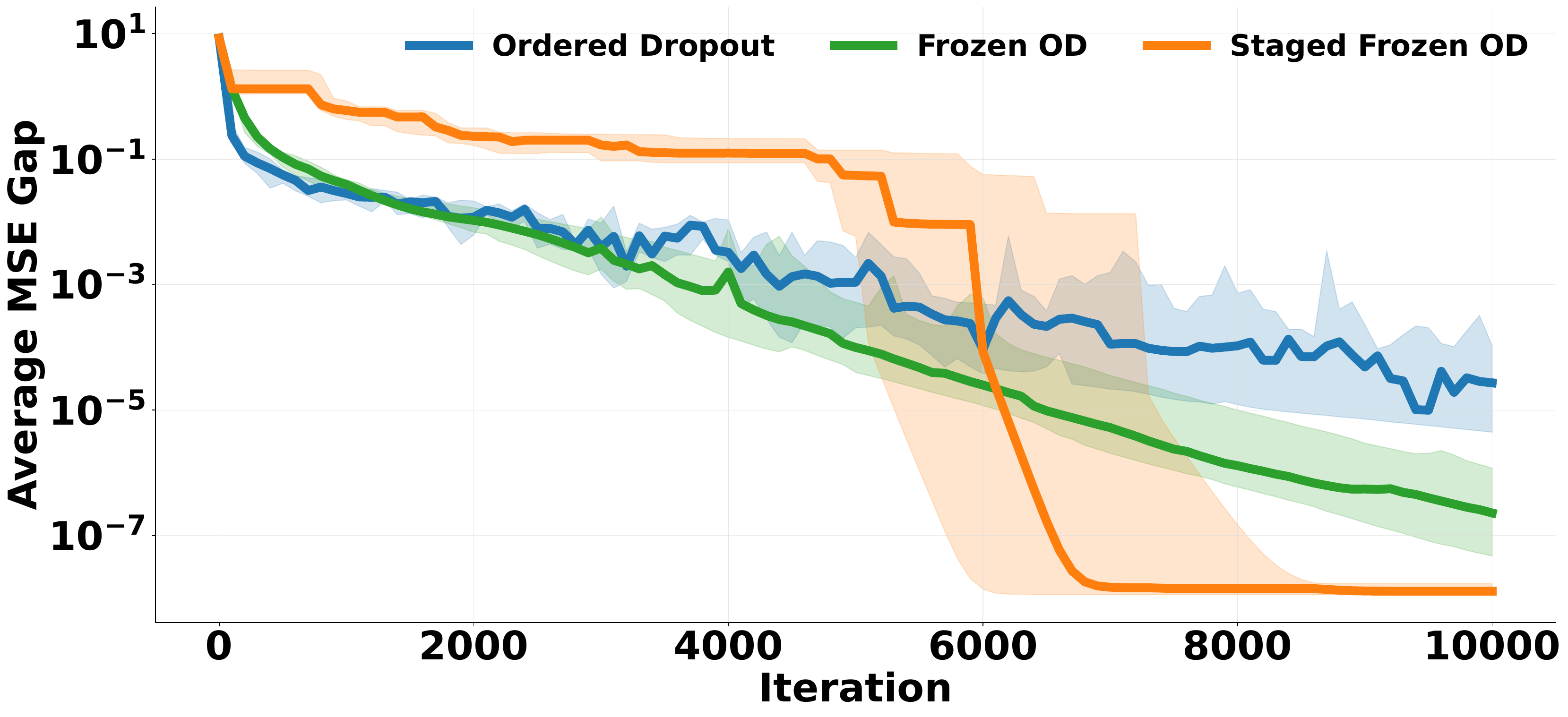}
    \caption{Comparison of average difference with truth SVD MSE solution across all width of three SVD learning techniques: Ordered Dropout, Frozen Ordered Dropout and Staged Frozen Ordered Dropout for best learning rates. We plot the median over 10 seeds and the $P_{25}$--$P_{75}$ region.}
    \label{fig:multiple_seeds_sythetic}
  \end{figure}

\subsubsection{Results}
\label{app:synthetic_results}
Figure~\ref{fig:multiple_seeds_sythetic} shows the gap evaluation for different methods with respect to different seeds. Across $10$ independent optimization seeds, curves report the median average MSE gap, while the shaded regions represent the $P_{25}$--$P_{75}$ interval. After 10,000 iterations, Ordered Dropout reaches a median gap of $2.72\times10^{-5}$ with an interquartile range of $[4.44\times10^{-6},\,1.06\times10^{-4}]$; Frozen OD reaches $2.29\times10^{-7}$ with $[4.73\times10^{-8},\,1.19\times10^{-6}]$; and Staged Frozen OD reaches $1.29\times10^{-8}$ with $[1.14\times10^{-8},\,1.72\times10^{-8}]$.
Thus, Frozen OD reduces the median final gap by approximately two orders of magnitude relative to Ordered Dropout, while staging provides a further improvement of more than one order of magnitude. The final interquartile intervals do not overlap, indicating that the improvement is consistent.

  \begin{figure*}[t]
    \centering
    \includegraphics[width=\linewidth]{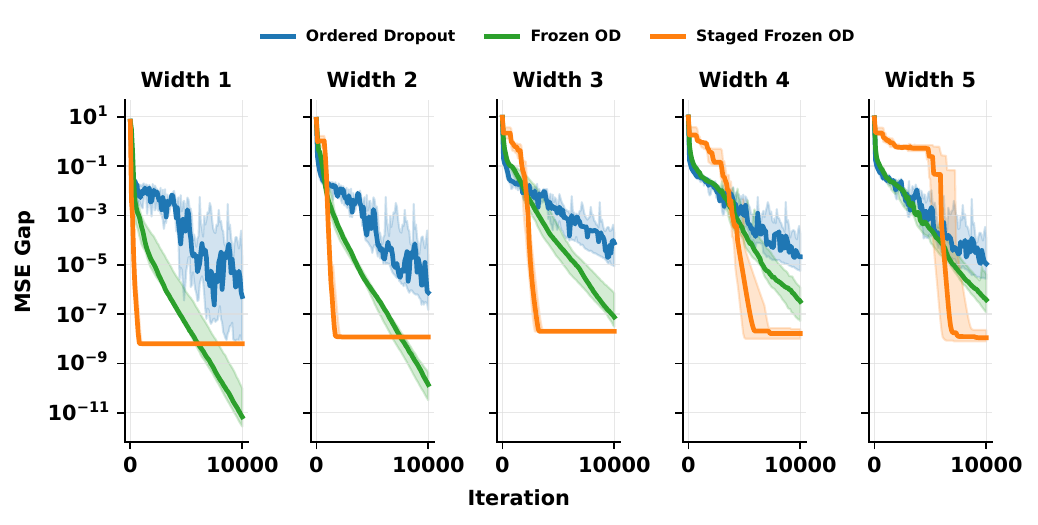}
    \caption{Comparison of  difference with truth SVD MSE solution for all width of three SVD learning techniques: Ordered Dropout, Frozen Ordered Dropout and Staged Frozen Ordered Dropout for best learning rates. We plot the median over 10 seeds and the $P_{25}$--$P_{75}$ region.}
    \label{fig:multiple_seeds_sythetic_all_k}
  \end{figure*}

Moreover, figure~\ref{fig:multiple_seeds_sythetic_all_k} reports the decomposition of the average gap for all widths. We see that the biggest improvement is in the smaller widths, since Ordered Dropout technique pushes them consistently not to optimum.

\begin{figure}[t]
    \centering
    \includegraphics[width=0.6\linewidth]{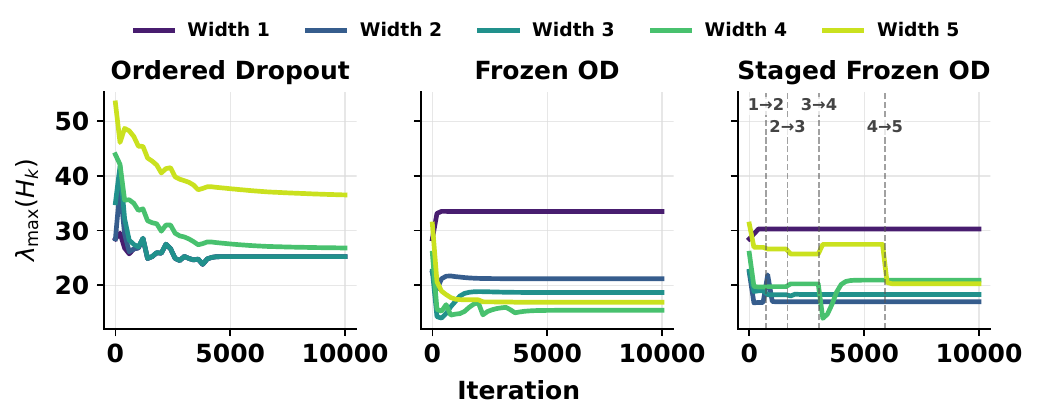}
    \caption{Largest eigenvalue of \( H_k \), the Hessian of \( L_k \) with respect to the parameters that a method updates at width \( k \) (the prefix \( \theta_{1:k} \) for Ordered Dropout, the block \( \theta_k \) for Frozen OD and Staged Frozen OD). Same run as Figure~\ref{fig:sythetic_best_average}, evaluated every 200 iterations. The dashed lines mark the width transitions of Staged Frozen OD.}
    \label{fig:curvature_synthetic}
  \end{figure}

Finally, Figure~\ref{fig:curvature_synthetic} shows the largest eigenvalue of \( H_k \) during training, which we discuss in Section~\ref{sec:experiments}.

  \begin{figure}[t]
    \centering

    \begin{subfigure}[t]{0.32\linewidth}
        \centering
        \includegraphics[width=\linewidth]{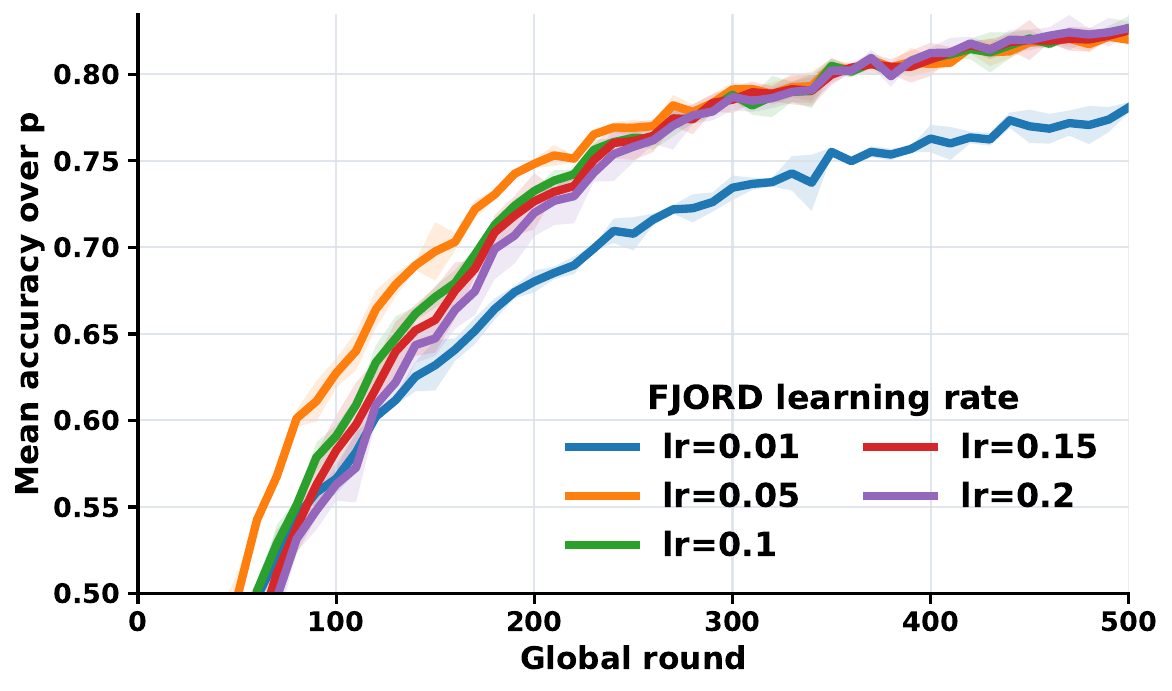}
        \caption{FjORD (full width)}
    \end{subfigure}
    \hfill
    \begin{subfigure}[t]{0.32\linewidth}
        \centering
        \includegraphics[width=\linewidth]{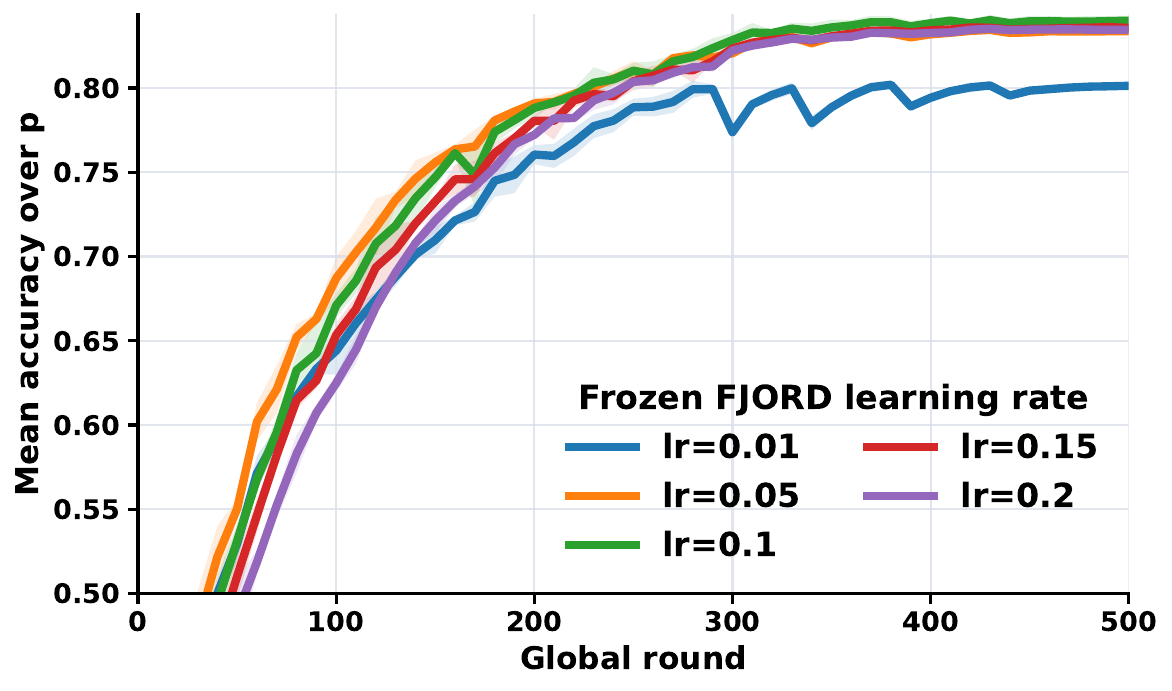}
        \caption{Staged Frozen FjORD}
    \end{subfigure}
    \hfill
    \begin{subfigure}[t]{0.32\linewidth}
        \centering
        \includegraphics[width=\linewidth]{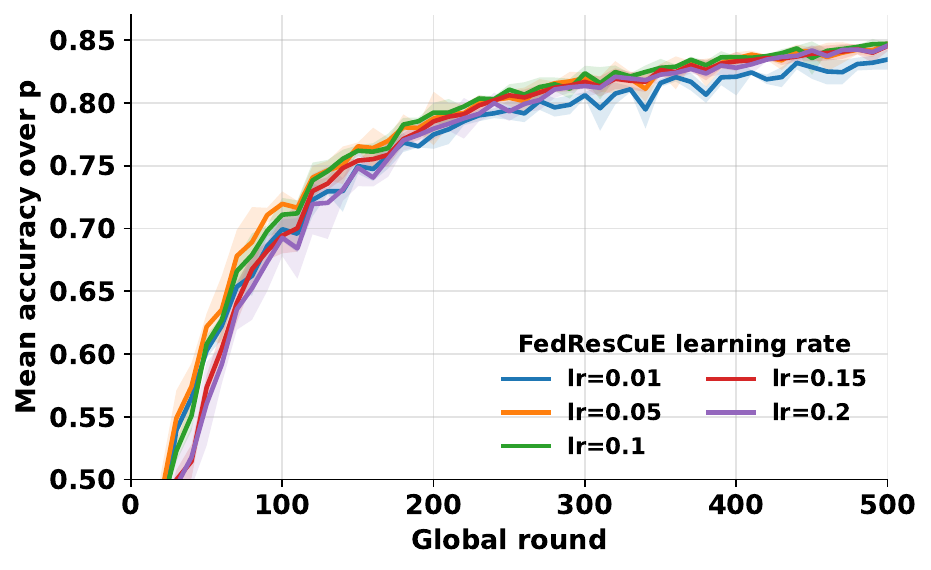}
        \caption{FedResCuE}
    \end{subfigure}

    \caption{Learning rate comparison on CIFAR-10 (IID split) for FjORD (full width), Staged Frozen FjORD, and FedResCuE. The plot illustrates the average accuracy over different model sizes $p$ by rounds of communication. }
    \label{fig:lr_comparision}
  \end{figure}
  
\subsection{CIFAR-10}
\label{app:cifar10}

\subsubsection{Setup}

We evaluate FjORD, FjORD (full width), FedResCuE, Frozen FjORD, Staged Frozen FjORD, and Staged Frozen FjORD (equal stage budget) on CIFAR-10~\cite{krizhevsky2009learning} with heterogeneous client capabilities. The federation consists of $100$ clients. In the IID split, the CIFAR-10 training set is shuffled and split into $100$ equal-size partitions, giving $500$ training examples per client. In the non-IID split, the examples of each class are distributed across clients with proportions drawn from a Dirichlet distribution with $\alpha = 0.5$~\citep{li2022federated}, giving $169$ to $1027$ training examples per client. Evaluation is performed centrally on the standard CIFAR-10 test set. Training images are augmented using random cropping and horizontal flipping, followed by normalization; test images are only normalized.

The backbone model is an ordered-dropout ResNet-18~\cite{he2016deep} adapted for CIFAR-10. The network follows the standard ResNet-18 block structure with four residual stages containing $[2,2,2,2]$ basic blocks. Ordered-dropout convolution, batch-normalization, and linear layers allow a single global model to instantiate five nested subnetworks with widths
\[
p \in \{0.2,0.4,0.6,0.8,1.0\}.
\]
A width-$p$ model uses the first $\lceil pC\rceil$ channels of each ordered layer, where $C$ is the corresponding full-model channel count.

Client heterogeneity is represented through maximum-width capabilities. Each client is assigned a maximum supported width $p_{\max}$, uniformly across the five width tiers. Thus, each tier contains $20$ clients. For the staged methods, during a stage with active width $p$, only clients with $p_{\max}\ge p$ are eligible for training. Consequently, the number of eligible clients decreases from $100$ at width $0.2$ to $20$ at width $1.0$. For FjORD, FjORD (full width), FedResCuE, and Frozen FjORD, all $100$ clients are eligible in every round.

Training is run for $500$ communication rounds. In each round, $10$ eligible clients are sampled uniformly without replacement. Each selected client performs one local epoch with batch size $32$. We use SGD with momentum $0$, weight decay $10^{-4}$. Server-side evaluation is performed every $10$ rounds for all five widths.

For all six methods, we run experiments with three random seeds, and report mean and standard deviation across seeds. For FjORD (full width), Staged Frozen FjORD, and FedResCuE, we additionally sweep the learning rate over
\[
\{0.01,0.05,0.1,0.15,0.2\}
\]

FjORD samples a width $p \le p_{\max}$ uniformly for every local batch, as in the original method, while FjORD (full width) trains each client only at width $p_{\max}$. Frozen FjORD draws one width $p \le p_{\max}$ per client and round and trains only the ring added at that width. Staged Frozen FjORD uses the staged protocol, starting from width $0.2$ and progressively switching to larger widths. The stage of width $0.2$ lasts $420$ rounds and each later stage lasts $20$ rounds (Appendix~\ref{app:stage_lengths}). When moving to a wider stage, Staged Frozen FjORD freezes the smaller learned blocks and trains only the newly introduced higher-width parameters, reducing interference with previously learned subnetworks. Staged Frozen FjORD (equal stage budget) uses the same protocol, but gives every width $100$ rounds.

FedResCuE~\citep{zhu2022resilient} has no public implementation, so we implement its progressive self-distillation in our setting. All connections are reliable, so no parameters are lost in transmission. For every local batch, a client goes through all widths $p \le p_{\max}$ in increasing order. At each width, it takes one SGD step that updates only the parameters added at this width. The loss of this step is the cross-entropy plus the KL divergence to the output of the client's width-$p_{\max}$ model. The client then takes one cross-entropy step on all parameters of its width-$p_{\max}$ model. A client with $p_{\max} = 1.0$ thus takes six SGD steps per batch, while a client of the other methods takes one. The client uploads its width-$p_{\max}$ subnetwork, as in FjORD, and the server averages each parameter over the clients that hold it. The widths, the batch normalization layers, and the optimizer are those of the other methods.

\paragraph{Learning rate comparison.}
  We sweep learning rates $\{0.01, 0.05, 0.1, 0.15, 0.2\}$ for FjORD (full width), Staged Frozen FjORD, and FedResCuE on the IID split using three random seeds. For each run, we report the final test accuracy at round 500 for all submodel widths $p \in \{0.2, 0.4, 0.6, 0.8, 1.0\}$, and select the best learning rate by averaging accuracy over widths and seeds.
  
  We ran this sweep before we fixed the stage lengths. In it, Staged Frozen FjORD uses an adaptive scheduler. It monitors an exponential moving average of the client training loss, checks progress every $10$ rounds, and switches to the next width when the loss stops improving, subject to minimum stage lengths $[40,40,50,50,70]$. A stage also ends when the remaining rounds are only enough for the minimum lengths of the later stages. At $\eta = 0.1$, the training loss keeps improving until this limit is reached, so the stages last $290$, $40$, $50$, $50$, and $70$ rounds.

  All three methods achieve their best average performance at $\eta = 0.1$ as it is shown in Table~\ref{tab:lr_comparison}, and we use $\eta = 0.1$ for all six methods and both splits. Moreover, averaged accuracy curves are demonstrated in Figure~\ref{fig:lr_comparision}, where we see that almost all of methods except $lr=0.01$ have similar convergence speed.

  At this learning rate, FjORD (full width) obtains an average final accuracy of $82.68 \pm 0.69$, while Staged Frozen FjORD improves this to $84.00 \pm 0.30$. The gain is largest for the smallest submodel: at $p=0.2$, Staged Frozen FjORD improves accuracy from $77.38$ to $82.37$, a $+4.99$ percentage point gain. For intermediate widths and $p=1.0$, Staged Frozen FjORD remains comparable or slightly better, except at $p=0.8$, where FjORD (full width) is marginally higher. With the stage lengths of the main experiments, Staged Frozen FjORD reaches $84.71 \pm 0.11$.

  \begin{table}[t]
    \caption{Learning rate comparison on CIFAR-10 (IID split). We report the final-round metrics averaged over submodel widths $p \in \{0.2,0.4,0.6,0.8,1.0\}$ and three random seeds.}
    \label{tab:lr_comparison}
    \centering
    \resizebox{\ifdim\width>\linewidth\linewidth\else\width\fi}{!}{%
    \begin{tabular}{lccccc}
    \toprule
    Metric & $0.01$ & $0.05$ & $0.10$ & $0.15$ & $0.20$ \\
    \midrule
    Accuracy, FjORD (full width)
    & $78.09 \pm 0.30$
    & $81.99 \pm 0.20$
    & $\mathbf{82.68 \pm 0.69}$
    & $82.53 \pm 0.17$
    & $82.67 \pm 0.38$ \\

    Accuracy, Staged Frozen FjORD
    & $80.14 \pm 0.20$
    & $83.38 \pm 0.09$
    & $\mathbf{84.00 \pm 0.30}$
    & $83.57 \pm 0.19$
    & $83.47 \pm 0.15$ \\

    Accuracy, FedResCuE
    & $83.45 \pm 0.81$
    & $84.69 \pm 0.24$
    & $\mathbf{84.71 \pm 0.11}$
    & $84.53 \pm 0.41$
    & $84.56 \pm 0.23$ \\

    NLL, FjORD (full width)
    & $0.695 \pm 0.013$
    & $0.614 \pm 0.014$
    & $0.567 \pm 0.020$
    & $0.577 \pm 0.020$
    & $\mathbf{0.563 \pm 0.020}$ \\

    NLL, Staged Frozen FjORD
    & $0.584 \pm 0.006$
    & $0.493 \pm 0.003$
    & $\mathbf{0.481 \pm 0.010}$
    & $0.494 \pm 0.004$
    & $0.494 \pm 0.004$ \\

    NLL, FedResCuE
    & $0.596 \pm 0.058$
    & $0.527 \pm 0.008$
    & $0.539 \pm 0.022$
    & $0.542 \pm 0.027$
    & $\mathbf{0.526 \pm 0.013}$ \\
    \bottomrule
    \end{tabular}%
    }
  \end{table}

\subsubsection{Results}

  \begin{figure*}[t!]
    \centering
    \includegraphics[width=\linewidth]{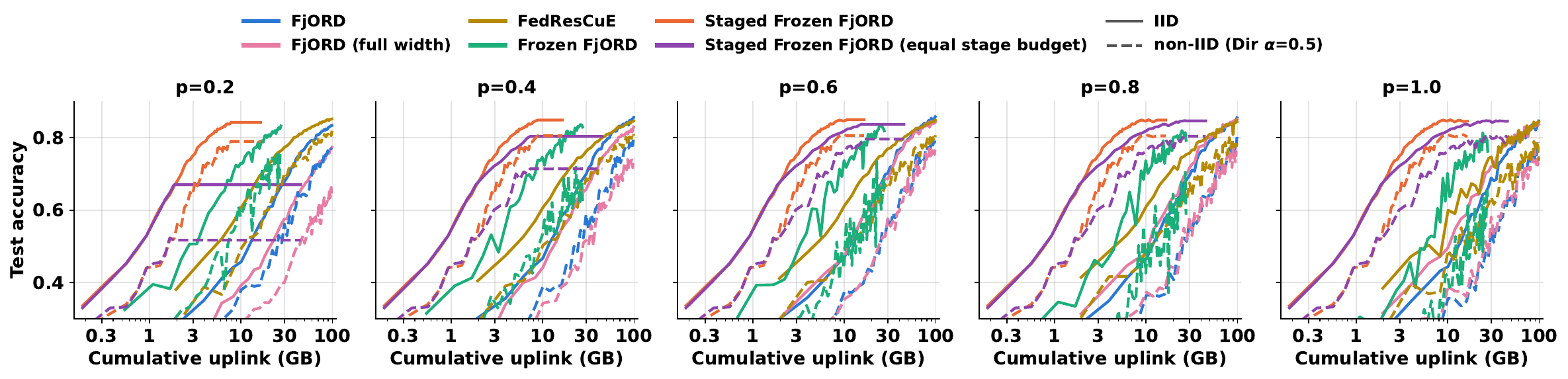}
    \caption{
        CIFAR-10 test accuracy of the width-\(p\) subnetworks against the cumulative uplink of all clients (measured bytes, log scale) over 500 rounds. Solid lines: IID split; dashed lines: non-IID split (Dirichlet, \(\alpha = 0.5\)). Curves show the mean over three random seeds. FjORD samples a width for every local batch; FjORD (full width) trains each client only at its largest width and uploads the same width-\(p_{\max}\) subnetwork as FjORD, so the two have nearly the same uplink; FedResCuE trains all widths up to \(p_{\max}\) on every local batch and also uploads this subnetwork; Frozen FjORD trains one randomly drawn ring per round; the staged variants train the widths in order, with stages of 420, 20, 20, 20, and 20 rounds or with stages of 100 rounds. For a staged method, a width whose stage has not started is scored with the widest width trained so far.
    }
    \label{fig:cifar_10_accuracy}
  \end{figure*}

  \begin{figure*}[t]
    \centering
    \includegraphics[width=\linewidth]{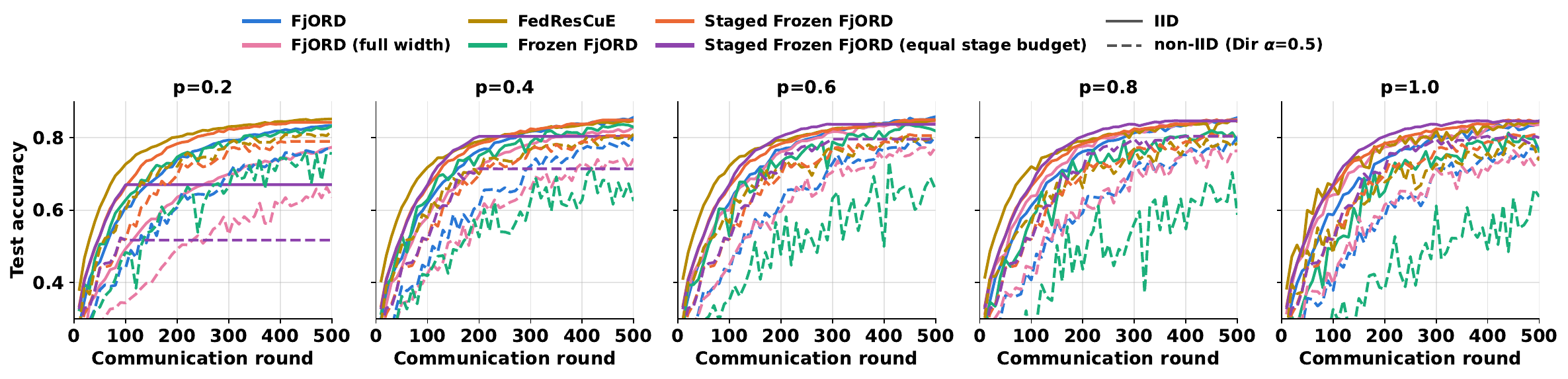}
    \caption{
        CIFAR-10 test accuracy of the width-\(p\) subnetworks against the communication round, over 500 rounds. The runs, line styles, and scoring of the staged methods are the same as in Figure~\ref{fig:cifar_10_accuracy}.
    }
    \label{fig:cifar_10_accuracy_rounds}
  \end{figure*}

Figure~\ref{fig:cifar_10_accuracy} shows the test accuracy of each width against the cumulative uplink; Figure~\ref{fig:mean_accuracy_vs_uplink} in Section~\ref{sec:experiments} shows the average over the widths. For every uplink budget up to the $16.4$~GB that Staged Frozen FjORD uses, it is more accurate than FjORD, FjORD (full width), and Frozen FjORD at every width and on both splits.
Figure~\ref{fig:cifar_10_accuracy_rounds} shows the same curves against the communication round.

FedResCuE needs fewer rounds than FjORD, but it takes up to six SGD steps per batch and uploads as much as FjORD in every round. On the IID split, it ends at $84.71 \pm 0.11$ on average after $99.0$~GB, against $85.01 \pm 0.27$ for FjORD with the same uplink and $84.71 \pm 0.11$ for Staged Frozen FjORD after $16.4$~GB. On the non-IID split, it ends at $79.15 \pm 3.35$, against $79.28 \pm 1.58$ for FjORD and $80.18 \pm 0.40$ for Staged Frozen FjORD. On both splits, FedResCuE is less accurate than Staged Frozen FjORD at every width for every uplink budget that Staged Frozen FjORD uses. At $16.4$~GB its average accuracy is $67.9\%$ on the IID split and $53.6\%$ on the non-IID split.

\subsection{CIFAR-100}
\label{app:cifar100}

\subsubsection{Setup}

We evaluate FjORD, FjORD (full width), FedResCuE, Frozen FjORD, Staged Frozen FjORD, and Staged Frozen FjORD (equal stage budget) on CIFAR-100~\cite{krizhevsky2009learning}. The federation of $100$ clients, the five widths, the maximum-width capabilities, the client sampling, the augmentation, and the central evaluation are the same as for CIFAR-10. In the IID split, each client has $500$ training examples. In the non-IID split, the examples of each class are distributed across clients with proportions drawn from a Dirichlet distribution with $\alpha = 0.5$, giving $350$ to $595$ training examples per client.

The backbone model is an ordered-dropout ResNet-34~\cite{he2016deep} with four residual stages containing $[3,4,6,3]$ basic blocks. Training is run for $1500$ communication rounds, with $10$ eligible clients sampled in each round. Each selected client performs one local epoch with batch size $64$. We use SGD with learning rate $0.1$, chosen by the sweep below, momentum $0$, and weight decay $10^{-4}$. FedResCuE uses learning rate $0.05$, the best value of its own sweep. Server-side evaluation is performed every $10$ rounds for all five widths.

In Staged Frozen FjORD, the stage of width $0.2$ lasts $1260$ rounds and each later stage lasts $60$ rounds (Appendix~\ref{app:stage_lengths}). Staged Frozen FjORD (equal stage budget) gives every width $300$ rounds. FedResCuE is implemented as for CIFAR-10. For all six methods, we run experiments with three random seeds, and report mean and standard deviation across seeds.

\subsubsection{Results}

  \begin{figure*}[t]
    \centering
    \includegraphics[width=\linewidth]{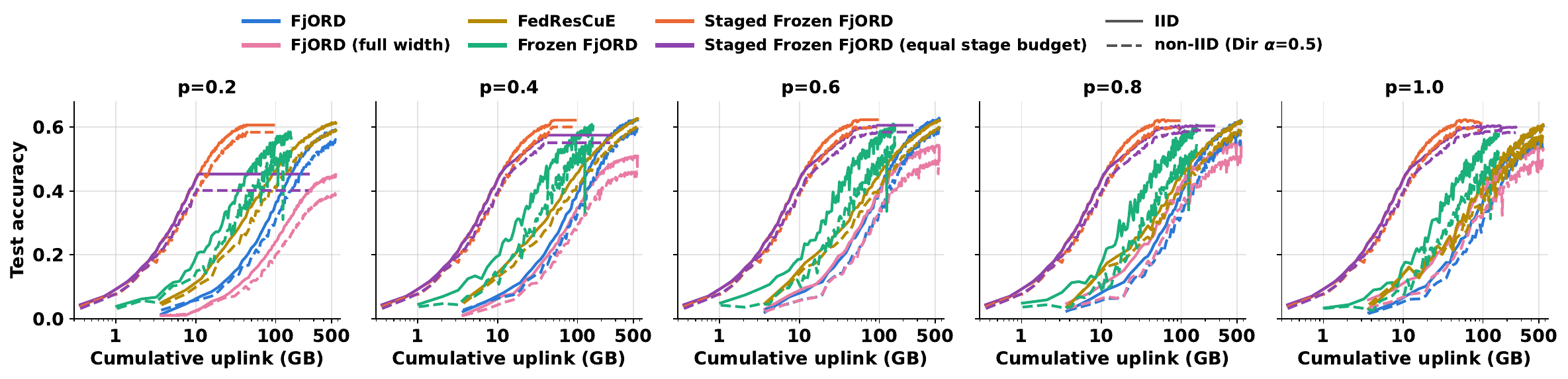}
    \caption{
        CIFAR-100 test accuracy of the width-\(p\) subnetworks against the cumulative uplink of all clients (measured bytes, log scale) over 1500 rounds. Solid lines: IID split; dashed lines: non-IID split (Dirichlet, \(\alpha = 0.5\)). Curves show the mean over three random seeds. Staged Frozen FjORD uses stages of 1260, 60, 60, 60, and 60 rounds, and the equal-stage-budget variant uses stages of 300 rounds. For a staged method, a width whose stage has not started is scored with the widest width trained so far.
    }
    \label{fig:cifar100_accuracy}
  \end{figure*}

  \begin{figure*}[t]
    \centering
    \includegraphics[width=\linewidth]{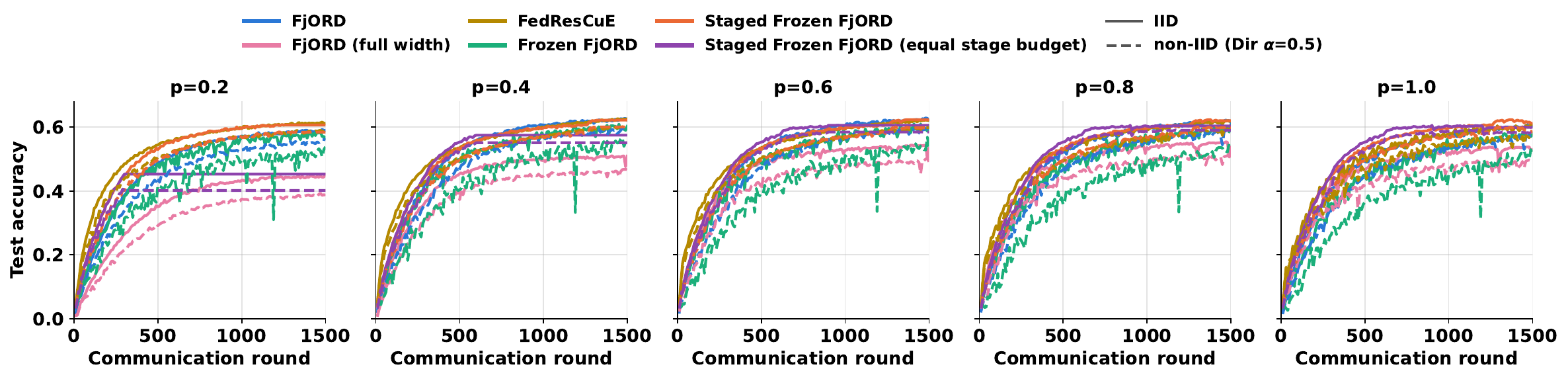}
    \caption{
        CIFAR-100 test accuracy of the width-\(p\) subnetworks against the communication round, over 1500 rounds. The runs, line styles, and scoring of the staged methods are the same as in Figure~\ref{fig:cifar100_accuracy}.
    }
    \label{fig:cifar100_accuracy_rounds}
  \end{figure*}

  \begin{table*}[t]
    \caption{CIFAR-100 test accuracy (\%) of the width-\(p\) subnetworks at round 1500, their average over the five widths, and the cumulative uplink of all clients. Mean and standard deviation are computed over three random seeds.}
    \label{tab:cifar100_widths}
    \centering
    \resizebox{\linewidth}{!}{%
    \begin{tabular}{llccccccc}
    \toprule
    Split & Method & $p=0.2$ & $p=0.4$ & $p=0.6$ & $p=0.8$ & $p=1.0$ & Average & Uplink (GB) \\
    \midrule
    IID & FjORD & $59.00 \pm 0.48$ & $62.20 \pm 0.59$ & $62.10 \pm 0.58$ & $61.49 \pm 0.57$ & $60.30 \pm 1.09$ & $61.02 \pm 0.60$ & $565.9$ \\
     & FjORD (full width) & $45.11 \pm 0.85$ & $50.91 \pm 0.52$ & $53.43 \pm 1.26$ & $53.73 \pm 1.91$ & $52.96 \pm 0.75$ & $51.23 \pm 0.62$ & $565.9$ \\
     & FedResCuE & $61.17 \pm 0.18$ & $62.59 \pm 0.71$ & $62.08 \pm 0.10$ & $61.87 \pm 0.30$ & $60.73 \pm 0.31$ & $61.69 \pm 0.24$ & $566.9$ \\
     & Frozen FjORD & $56.50 \pm 2.07$ & $60.25 \pm 0.69$ & $60.48 \pm 1.38$ & $60.59 \pm 0.65$ & $57.76 \pm 1.04$ & $59.12 \pm 1.04$ & $156.4$ \\
     & Staged Frozen FjORD & $60.64 \pm 0.97$ & $62.18 \pm 0.62$ & $62.30 \pm 0.41$ & $62.00 \pm 0.53$ & $61.17 \pm 0.53$ & $61.66 \pm 0.60$ & $94.3$ \\
     & Staged Frozen FjORD (equal stage budget) & $45.27 \pm 0.34$ & $57.47 \pm 0.28$ & $60.57 \pm 0.79$ & $60.35 \pm 1.20$ & $59.95 \pm 0.83$ & $56.72 \pm 0.62$ & $257.2$ \\
    \midrule
    Non-IID & FjORD & $56.00 \pm 0.28$ & $59.56 \pm 0.31$ & $60.10 \pm 0.17$ & $58.92 \pm 0.28$ & $56.96 \pm 0.15$ & $58.31 \pm 0.15$ & $565.9$ \\
     & FjORD (full width) & $38.70 \pm 0.65$ & $46.48 \pm 0.15$ & $49.14 \pm 0.65$ & $50.49 \pm 0.76$ & $49.59 \pm 0.95$ & $46.88 \pm 0.57$ & $565.9$ \\
     & FedResCuE & $59.40 \pm 1.44$ & $60.31 \pm 1.31$ & $59.87 \pm 1.37$ & $59.25 \pm 1.29$ & $57.65 \pm 1.41$ & $59.29 \pm 1.31$ & $566.9$ \\
     & Frozen FjORD & $53.81 \pm 2.65$ & $55.49 \pm 1.69$ & $53.93 \pm 0.95$ & $54.15 \pm 2.90$ & $51.73 \pm 1.71$ & $53.82 \pm 1.42$ & $156.0$ \\
     & Staged Frozen FjORD & $58.40 \pm 0.28$ & $60.04 \pm 0.54$ & $59.77 \pm 0.69$ & $59.75 \pm 0.40$ & $58.29 \pm 0.71$ & $59.25 \pm 0.50$ & $94.3$ \\
     & Staged Frozen FjORD (equal stage budget) & $40.14 \pm 1.46$ & $55.12 \pm 1.37$ & $58.44 \pm 1.04$ & $59.02 \pm 0.67$ & $58.25 \pm 0.85$ & $54.19 \pm 1.06$ & $257.2$ \\
    \bottomrule
    \end{tabular}%
    }
  \end{table*}

Figure~\ref{fig:cifar100_accuracy} shows the test accuracy of each width against the cumulative uplink, and Table~\ref{tab:cifar100_widths} reports the accuracy at round 1500. For every uplink budget up to the $94.3$~GB that Staged Frozen FjORD uses, it is more accurate than FjORD, FjORD (full width), and Frozen FjORD at every width and on both splits. After its first stage (round 1260, $45.0$~GB), the width-$0.2$ subnetwork reaches $60.6\%$ on the IID split and $58.4\%$ on the non-IID split. After 110 rounds and $42.1$~GB, FjORD is at most $22.8\%$ at every width. Figure~\ref{fig:cifar100_accuracy_rounds} shows the same curves against the communication round.

At round 1500, Staged Frozen FjORD is ahead of FjORD at every width except $p=0.4$ on the IID split, where the two are within $0.1$ points, and except $p=0.6$ on the non-IID split, where FjORD is $0.3$ points ahead. The largest gap is at $p=0.2$, with $1.6$ points on the IID split and $2.4$ points on the non-IID split.

Frozen FjORD ends $1.4$ to $4.1$ points below Staged Frozen FjORD on the IID split and $4.6$ to $6.6$ points below on the non-IID split, and it uploads $156$~GB against $94.3$~GB. For Staged Frozen FjORD (equal stage budget), the width-$0.2$ subnetwork is trained for $300$ rounds instead of $1260$ and ends $15.4$ and $18.3$ points lower. At $p \ge 0.6$, the two staged variants differ by at most $1.7$ points, and the equal-stage-budget variant uses $257.2$~GB. FjORD (full width) ends $7.3$ to $13.9$ points below FjORD on the IID split and $7.4$ to $17.3$ points below on the non-IID split, with the largest gap at $p=0.2$.

At round 1500, FedResCuE and Staged Frozen FjORD reach the same average accuracy on both splits. On the IID split, FedResCuE reaches $61.69 \pm 0.24$ against $61.66 \pm 0.60$ for Staged Frozen FjORD and $61.02 \pm 0.60$ for FjORD. It is ahead of Staged Frozen FjORD by at most $0.5$ points at $p \in \{0.2, 0.4\}$ and behind by at most $0.4$ points at the other widths. On the non-IID split, it reaches $59.29 \pm 1.31$ against $59.25 \pm 0.50$ for Staged Frozen FjORD and $58.31 \pm 0.15$ for FjORD. There it is ahead by at most $1.0$ points at $p \in \{0.2, 0.4, 0.6\}$ and behind by at most $0.6$ points at $p \in \{0.8, 1.0\}$. FedResCuE uploads $566.9$~GB, as much as FjORD, and takes up to six SGD steps per batch. For every uplink budget up to the $94.3$~GB that Staged Frozen FjORD uses, FedResCuE is less accurate at every width on both splits. At $94.3$~GB its average accuracy is $43.6\%$ on the IID split and $38.5\%$ on the non-IID split.

\subsubsection{Learning rate comparison}
\label{app:cifar100_lr}
  We sweep the learning rate for FjORD, Staged Frozen FjORD, and FedResCuE on the IID split using three random seeds: over $\{0.01, 0.05, 0.1, 0.15, 0.2\}$ for the three methods and, because Staged Frozen FjORD was best at the largest of these values, also over $\{0.25, 0.3\}$ for Staged Frozen FjORD. As for CIFAR-10, we select the learning rate by the test accuracy at the final round, averaged over the five widths and the seeds.

  In this sweep, Staged Frozen FjORD does not use hand-set stage lengths but the adaptive scheduler of the CIFAR-10 learning rate sweep. It monitors an exponential moving average of the client training loss, checks progress every $10$ rounds, and switches to the next width when the loss stops improving, subject to minimum stage lengths $[120,120,150,150,210]$, three times those of the CIFAR-10 sweep. A stage also ends when the remaining rounds are only enough for the minimum lengths of the later stages. On CIFAR-100, the training loss keeps improving until this limit is reached, so in all runs the stages last $870$, $120$, $150$, $150$, and $210$ rounds, and the uplink is $169.6$~GB.

\begin{figure*}[t]
    \centering
    \begin{subfigure}[t]{0.32\linewidth}
        \centering
        \includegraphics[width=\linewidth]{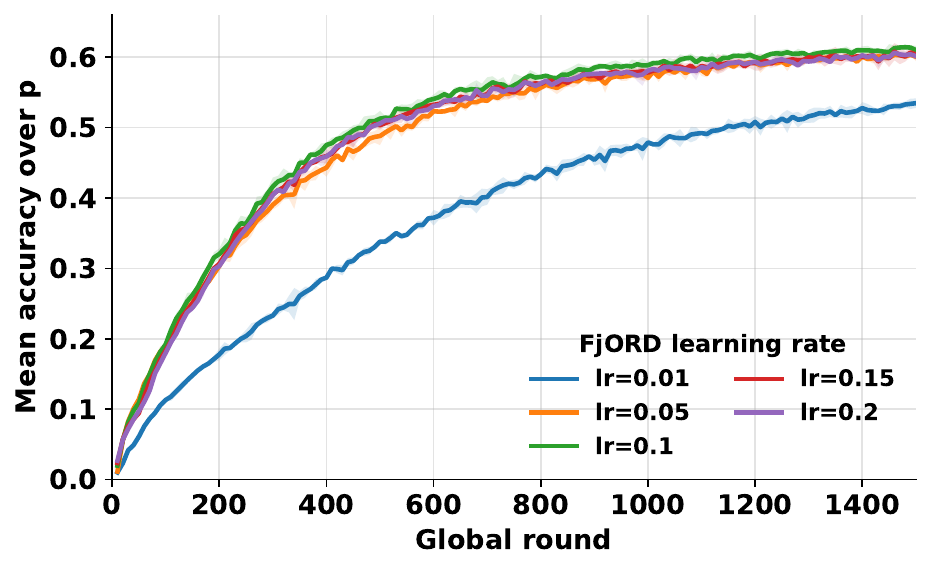}
        \caption{FjORD}
    \end{subfigure}
    \hfill
    \begin{subfigure}[t]{0.32\linewidth}
        \centering
        \includegraphics[width=\linewidth]{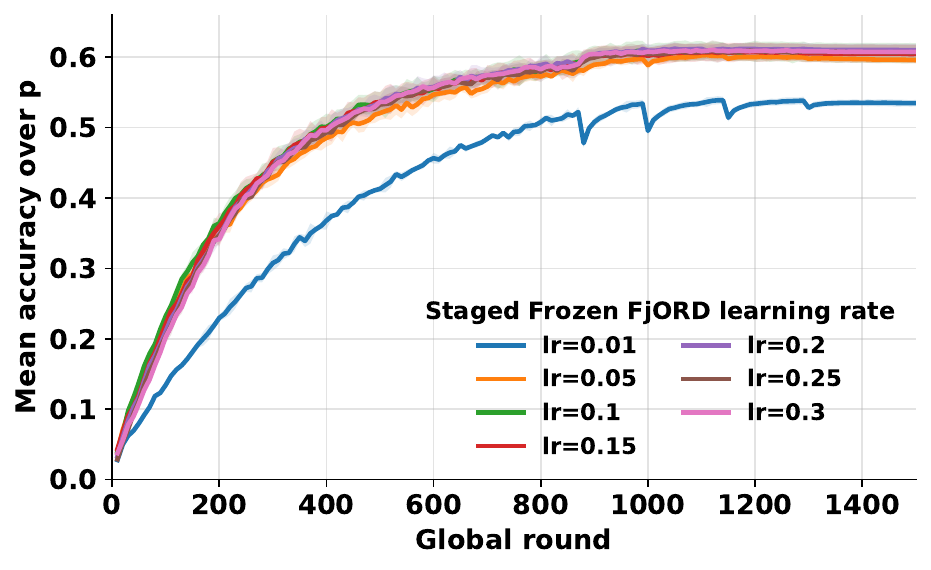}
        \caption{Staged Frozen FjORD}
    \end{subfigure}
    \hfill
    \begin{subfigure}[t]{0.32\linewidth}
        \centering
        \includegraphics[width=\linewidth]{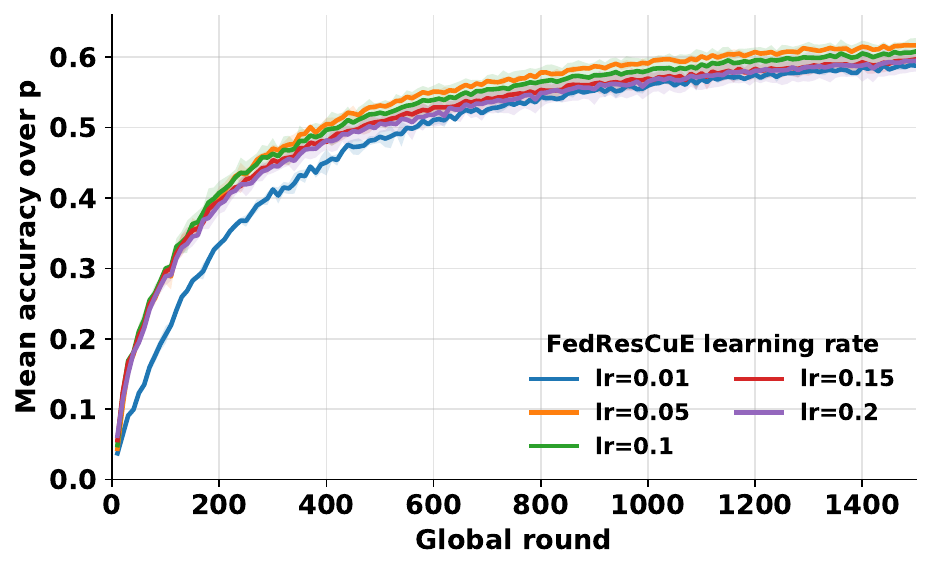}
        \caption{FedResCuE}
    \end{subfigure}
    \caption{Learning rate comparison for FjORD (left), Staged Frozen FjORD (middle), and FedResCuE (right) on CIFAR-100 (IID split): test accuracy averaged over the widths $p$ against the communication round, mean and standard deviation over three random seeds. For Staged Frozen FjORD, a width whose stage has not started is scored with the widest width trained so far.}
    \label{fig:cifar100_lr_comparison}
  \end{figure*}

  Table~\ref{tab:cifar100_lr_comparison} and Figure~\ref{fig:cifar100_lr_comparison} show the results. FjORD is best at $\eta = 0.1$, the value used in the main experiments, with an average accuracy of $61.02 \pm 0.60$ and $565.9$~GB of uplink. Staged Frozen FjORD is best at $\eta = 0.2$ with $61.00 \pm 0.88$, and for every learning rate from $0.1$ to $0.3$ its average accuracy is within $0.53$ points of this value, which is less than one standard deviation across seeds. With tuned learning rates, the two methods thus reach the same average accuracy, and Staged Frozen FjORD uploads $70.0\%$ less. At $\eta = 0.1$, the adaptive stages give $60.59 \pm 1.39$, against $61.66 \pm 0.60$ for the hand-set stages of Table~\ref{tab:cifar100_widths}. The test NLL of Staged Frozen FjORD is lower than that of FjORD at every learning rate. For both methods, all learning rates except $0.01$ give similar curves (Figure~\ref{fig:cifar100_lr_comparison}). FedResCuE is best at $\eta = 0.05$ with $61.69 \pm 0.24$, the value used in Table~\ref{tab:cifar100_widths}. Larger learning rates give between $59.50$ and $60.83$ with a standard deviation of at least $1.0$ across seeds.

  \begin{table*}[t]
    \caption{Learning rate comparison on CIFAR-100 (IID split). We report the test accuracy (\%) and NLL at round 1500, averaged over submodel widths $p \in \{0.2,0.4,0.6,0.8,1.0\}$, with mean and standard deviation over three random seeds. Staged Frozen FjORD uses the adaptive stage scheduler (stages of 870, 120, 150, 150, and 210 rounds in all runs). FjORD and FedResCuE were not run at $0.25$ and $0.3$.}
    \label{tab:cifar100_lr_comparison}
    \centering
    \resizebox{\linewidth}{!}{%
    \begin{tabular}{lccccccc}
    \toprule
    Metric & $0.01$ & $0.05$ & $0.10$ & $0.15$ & $0.20$ & $0.25$ & $0.30$ \\
    \midrule
    Accuracy, FjORD
    & $53.47 \pm 0.68$
    & $60.08 \pm 0.62$
    & $\mathbf{61.02 \pm 0.60}$
    & $60.38 \pm 0.55$
    & $60.15 \pm 0.53$
    & --
    & -- \\

    Accuracy, Staged Frozen FjORD
    & $53.48 \pm 0.46$
    & $59.60 \pm 0.51$
    & $60.59 \pm 1.39$
    & $60.47 \pm 1.25$
    & $\mathbf{61.00 \pm 0.88}$
    & $60.73 \pm 1.11$
    & $60.76 \pm 0.53$ \\

    Accuracy, FedResCuE
    & $58.80 \pm 0.09$
    & $\mathbf{61.69 \pm 0.24}$
    & $60.83 \pm 1.89$
    & $59.70 \pm 1.00$
    & $59.50 \pm 1.52$
    & --
    & -- \\

    NLL, FjORD
    & $\mathbf{1.800 \pm 0.034}$
    & $1.825 \pm 0.056$
    & $1.874 \pm 0.057$
    & $1.940 \pm 0.033$
    & $1.976 \pm 0.039$
    & --
    & -- \\

    NLL, Staged Frozen FjORD
    & $1.711 \pm 0.019$
    & $\mathbf{1.560 \pm 0.023}$
    & $1.569 \pm 0.064$
    & $1.590 \pm 0.061$
    & $1.580 \pm 0.038$
    & $1.601 \pm 0.065$
    & $1.607 \pm 0.022$ \\

    NLL, FedResCuE
    & $1.815 \pm 0.025$
    & $\mathbf{1.705 \pm 0.011}$
    & $1.732 \pm 0.102$
    & $1.763 \pm 0.050$
    & $1.753 \pm 0.049$
    & --
    & -- \\
    \bottomrule
    \end{tabular}%
    }
  \end{table*}

\subsection{Stage lengths}
\label{app:stage_lengths}
  In Staged Frozen FjORD, a frozen width cannot change later, and every wider width is trained on top of it. In our earlier runs, the stages lasted $290$, $40$, $50$, $50$, and $70$ rounds on CIFAR-10 and $900$, $150$, $150$, $150$, and $150$ rounds on CIFAR-100. In these runs, the accuracy of the width-$0.2$ subnetwork was still rising when its stage ended, while the wider widths gained little in the later part of their stages. We therefore ran a sweep in which each wider width trains for $K$ rounds and width $0.2$ trains for the remaining rounds, with $K \in \{20, 30, 40\}$ on CIFAR-10 and $K \in \{60, 80, 100\}$ on CIFAR-100. All other settings are those of Appendices~\ref{app:cifar10} and~\ref{app:cifar100}.

  Table~\ref{tab:stage_lengths} shows the results. On both datasets and both splits, every value of $K$ gives a higher average accuracy than the earlier stages, with less uplink. As for the learning rate, we select by the test accuracy at the final round. We use the shortest wider stages, $K = 20$ on CIFAR-10 and $K = 60$ on CIFAR-100, so each wider width trains for $4\%$ of the rounds. On CIFAR-10, this is the best value on both splits. On CIFAR-100, it is the best value on the non-IID split. On the IID split, $K = 80$ is $0.3$ points higher, which is less than one standard deviation across seeds.

  \begin{table}[t]
    \caption{Test accuracy (\%) at the final round, averaged over the five widths, for different stage lengths of Staged Frozen FjORD, with mean and standard deviation over three random seeds, and the cumulative uplink of all clients. Each wider width trains for $K$ rounds and width $0.2$ for the remaining rounds. The first row of each dataset gives the stages of our earlier runs.}
    \label{tab:stage_lengths}
    \centering
    \resizebox{\ifdim\width>\linewidth\linewidth\else\width\fi}{!}{%
    \begin{tabular}{llccc}
    \toprule
    Dataset & Stages (rounds) & IID & Non-IID & Uplink (GB) \\
    \midrule
    CIFAR-10 & $290/40/50/50/70$ & $84.00 \pm 0.30$ & $78.50 \pm 0.87$ & $29.6$ \\
     & $340/40/40/40/40$ ($K=40$) & $84.49 \pm 0.33$ & $79.40 \pm 0.85$ & $23.5$ \\
     & $380/30/30/30/30$ ($K=30$) & $84.58 \pm 0.17$ & $79.92 \pm 0.28$ & $20.0$ \\
     & $420/20/20/20/20$ ($K=20$) & $84.71 \pm 0.11$ & $80.18 \pm 0.40$ & $16.4$ \\
    \midrule
    CIFAR-100 & $900/150/150/150/150$ & $61.25 \pm 0.12$ & $58.01 \pm 0.88$ & $155.4$ \\
     & $1100/100/100/100/100$ ($K=100$) & $61.64 \pm 0.11$ & $58.48 \pm 1.07$ & $121.4$ \\
     & $1180/80/80/80/80$ ($K=80$) & $62.01 \pm 0.49$ & $59.06 \pm 0.99$ & $107.8$ \\
     & $1260/60/60/60/60$ ($K=60$) & $61.66 \pm 0.60$ & $59.25 \pm 0.50$ & $94.3$ \\
    \bottomrule
    \end{tabular}%
    }
  \end{table}

\clearpage
\subsection{Federated LoRA}
\label{app:lora}
\paragraph{Federated fine-tuning setup.}
We evaluate federated LoRA fine-tuning on the financial sentiment task using Qwen2.5-7B as the shared backbone. The model is adapted on the \texttt{flwrlabs/fingpt-sentiment-train} dataset, which is partitioned IID across 50 clients using Flower. In each communication round, 10\% of the clients are sampled, corresponding to five participating clients. Each selected client performs 30 local optimization steps with a batch size of 16, a maximum sequence length of 512, and no gradient accumulation. The learning rate is varied between $3\times10^{-4}$ and $3\times10^{-5}$, while the gradient norm is clipped at $0.5$. We apply LoRA to all supported linear modules and keep the pretrained backbone frozen. For FjORD and Staged Frozen FjORD we use Ordered Dropout on the LoRA adaptors, so the Ordered Dropout layer is applied in the hidden representation. Rank-$4$ adapters use $\alpha=8$, while rank-$16$ adapters use $\alpha=32$; in both cases, the LoRA $A$ matrices use the default PEFT initialization and the $B$ matrices are initialized to zero. Each method is repeated with three independent random seeds.

\paragraph{Methods and evaluation.}
We compare standard federated averaging of LoRA updates (FedAvg/FedIT) and FlexLoRA at fixed ranks $r\in\{4,16\}$ with two variable-rank approaches. FjORD uses a maximum rank of 16 and samples an active prefix rank uniformly from $\{1,\ldots,16\}$, updating the complete active prefix in each round. FedResCuE~\citep{zhu2022resilient} uses the rank grid $\{4,8,12,16\}$, the stages of Staged Frozen FjORD. For every local batch, a client takes one self-distillation step for each rank of the grid and one more step on the whole adapter, five optimizer steps in total. All clients exchange the whole rank-16 adapter in every round. Staged Frozen FjORD instead begins at rank 4 and expands the adapter in increments of four when the exponentially smoothed training loss reaches a plateau. A rank is retained for at least six rounds; the scheduler uses an EMA coefficient of $0.7$, a relative-improvement threshold of $0.005$, and a patience of one window. Previously learned adapter slices are frozen after each expansion, while inactive future slices are masked. Although the variable-rank jobs were configured to run for up to 36 rounds, the reported comparison uses the common first 25 rounds. FedResCuE is run for 10 rounds, which use $7.5$~GB. One of its three seeds is trained with gradient checkpointing to fit into the GPU memory, which computes the same gradients. After every round, the aggregated adapter is evaluated on Financial PhraseBank (FPB), FiQA, and Twitter Financial News Sentiment (TFNS). We report classification accuracy on each benchmark and their unweighted average, aggregated across seeds.

\paragraph{Results.}
Staged Frozen FjORD provided the strongest accuracy--communication trade-off in the low-budget regime. At approximately \(2.3\)~GB of cumulative communication, it achieved an average accuracy of \(86.52 \pm 0.97\%\) across FPB, FiQA, and TFNS. This was the highest mean score among the compared methods at the same budget, followed by rank-4 FedAvg with \(85.55 \pm 0.92\%\) and rank-4 FlexLoRA with \(85.19 \pm 1.21\%\). FedResCuE completed three rounds within this budget and reached \(82.78 \pm 1.68\%\). Plain FjORD reached \(81.89 \pm 3.09\%\), while the rank-16 FedAvg and FlexLoRA variants obtained \(80.12 \pm 3.23\%\) and \(73.70 \pm 3.39\%\), respectively. Staged Frozen FjORD achieved good results across the three benchmarks, reaching \(86.77\%\) on FPB, \(85.09\%\) on FiQA, and \(87.69\%\) on TFNS at this operating point. With substantially more communication, plain FjORD and rank-16 FedAvg eventually attained higher peak accuracies of \(88.69 \pm 0.45\%\) and \(88.45 \pm 0.36\%\), respectively. FedResCuE reached \(86.82 \pm 0.39\%\) after its ten rounds and \(7.5\)~GB.

  \begin{figure}[t]
    \centering
    \includegraphics[width=0.6\linewidth]{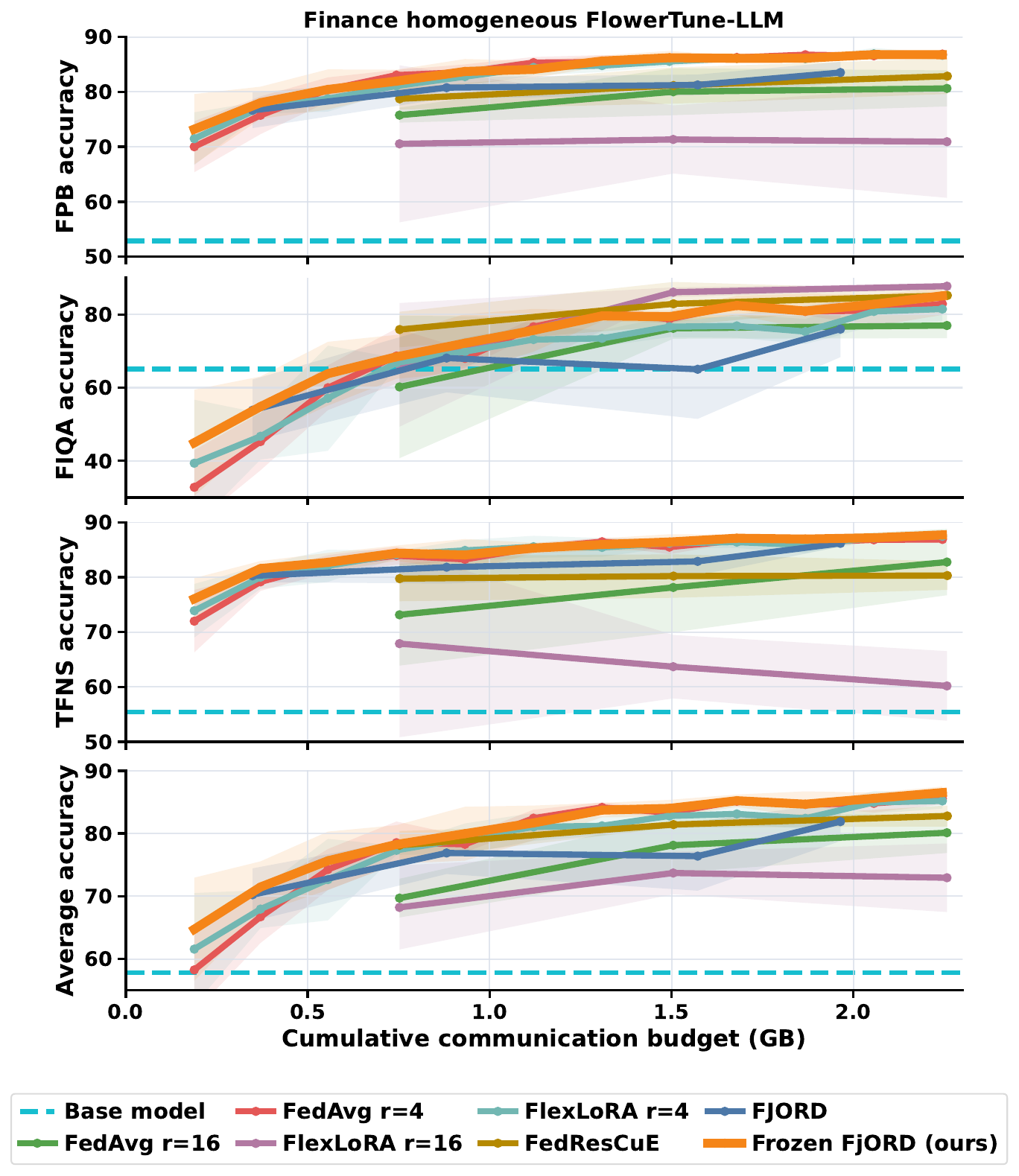}
    \caption{Finance homogeneous LoRA accuracy as a function of cumulative communication budget.  We report mean accuracy over three seeds on FPB, FiQA, TFNS, and their unweighted average, with shaded regions denoting one standard deviation.  The plot is truncated at 2.3~GB, the budget used for Table~\ref{tab:finance_homogeneous_23gb}. Staged Frozen FjORD achieves the best average accuracy within this communication regime while remaining competitive on all individual finance benchmarks.}
    \label{fig:finance_homogeneous_accuracy_vs_budget}
  \end{figure}

\end{document}